%% file: main.tex
\documentclass{article} 
\usepackage{iclr2027_conference,times}

\input{math_commands.tex}

\input{macro.tex}

\usepackage{hyperref}
\usepackage{url}
\usepackage{subcaption}
\usepackage{amsmath,amssymb}
\usepackage{natbib}
\usepackage{microtype}
\usepackage{caption}
\usepackage{fvextra}
\DeclareCaptionType{prompt}[Prompt][List of Prompts]
\usepackage{graphicx}
\usepackage{placeins}
\usepackage{booktabs}
\usepackage{multirow}
\usepackage{xcolor}
\usepackage{colortbl}
\input{appendices/prompts/highlight-style}
\usepackage{enumitem}
\title{\tool{}: Symbol-Indexed Navigation for Efficient Coding Agents}
\author{
Gwihwan Go$^{1}$,
Yujue Wang$^{1}$,
Chijin Zhou$^{2}$,
Quan Zhang$^{2}$,
Zhenpeng Chen$^{1}$\thanks{Corresponding author.},
Yu Jiang$^{1}$ \\
$^{1}$ Tsinghua University \\
$^{2}$ East China Normal University
}
\iclrfinalcopy
\begin{document}

\maketitle

\input{sections/abstract}
\input{sections/intro}
\input{sections/background}
\input{sections/design}

\input{sections/evaluation}

\input{sections/ablation}
\input{sections/related_work}
\input{sections/conclusion}
\subsubsection*{Acknowledgments}
We appreciate the reviewers’ valuable and insightful comments.
This research is supported by the National Natural Science Foundation of China (62641203, W2542036, 92682106) and the Beijing Natural Science Foundation (L2603006).

\newpage{}
\subsection*{AI use statement}

In this work, we used generative AI tools to polish the manuscript and assist
with developing and checking the theoretical derivations, and drafting sections of the paper.
We did not use generative AI tools to generate synthetic datasets, for research ideation, or to find related work.
The authors reviewed all AI-assisted content, including the
theoretical derivations and manuscript text, and take full
responsibility for the final paper, including any text, claims,
and artifacts produced with the assistance of generative AI.



\subsection*{Reproducibility statement}


We provide the complete source code for the implementations
described in this paper, instructions and procedures for reproducing
the experiments, and the raw data underlying all reported
experimental results.
Further, we explicitly explain every detail of the experiment, such as the environment, 
specific templates in Appendix~\ref{sec:experiment-details}.
Together, these materials support independent reproduction
and verification of our results.
We also report the API cost calculation protocol for the LLM version that we have used.
It can contribute to more reproducible and reliable results in our paper.



\bibliography{ref}
\bibliographystyle{iclr2027_conference}

\clearpage
\appendix
\section*{Appendix}
\addcontentsline{toc}{section}{Appendix}
\noindent\textbf{Appendix Contents}\par\smallskip
\begin{enumerate}[label=\Alph*., leftmargin=2em]
  \item \hyperref[app:implementation]{System Architecture}\dotfill\pageref{app:implementation}
  \item \hyperref[app:workflow-cases]{Case Studies}\dotfill\pageref{app:workflow-cases}
  \item \hyperref[app:overhead]{Runtime Overhead}\dotfill\pageref{app:overhead}
  \item \hyperref[app:discussion]{Discussion}\dotfill\pageref{app:discussion}
  \item \hyperref[sec:experiment-details]{Experiment Details}\dotfill\pageref{sec:experiment-details}
\end{enumerate}
\bigskip

\input{appendices/implementation.tex}
\input{appendices/cases.tex}

\input{appendices/overhead.tex}
\input{appendices/discussion.tex}
\input{appendices/experiment_details.tex}

\end{document}

%% file: math_commands.tex
\usepackage{amsmath,amsfonts,bm}

\def\eqref#1{equation~\ref{#1}}

\def\1{\bm{1}}

\DeclareMathAlphabet{\mathsfit}{\encodingdefault}{\sfdefault}{m}{sl}
\SetMathAlphabet{\mathsfit}{bold}{\encodingdefault}{\sfdefault}{bx}{n}



%% file: macro.tex
\newcommand{\dsflash}{\textsc{V4-Flash}}
\newcommand{\dsdpro}{\textsc{V4-Pro}}
\newcommand{\gpt}{\textsc{GPT-5.5}}
\newcommand{\mse}{\textsc{Mini-SWE-Agent}}
\newcommand{\pruner}{\textsc{SWE-Pruner}}
\newcommand{\tool}{\textsc{SWElsp}}

\newcommand{\locagent}{LocAgent}
\newcommand{\openhand}{\textsc{Openhands}}

\providecolor{colorsave}{RGB}{76,150,86}
\providecommand{\toksave}[1]{\,{\scriptsize\textcolor{colorsave}{$\downarrow$#1\%}}}
\providecommand{\tokinc}[1]{\,{\scriptsize\textcolor{red}{$\uparrow$#1\%}}}
\providecommand{\costsave}[1]{\,{\scriptsize\textcolor{colorsave}{$\downarrow$#1\%}}}
\providecommand{\costinc}[1]{\,{\scriptsize\textcolor{red}{$\uparrow$#1\%}}}

\providecommand{\rategain}[1]{\,{\scriptsize\textcolor{colorsave}{$\uparrow$#1}}}
\providecommand{\rateloss}[1]{\,{\scriptsize\textcolor{red}{$\downarrow$#1}}}
\providecommand{\nochange}[1]{\,{\scriptsize\textcolor{black}{- #1}}}

%% file: sections/abstract.tex
\begin{abstract}

Coding agents spend substantial token budgets exploring repositories
through text searches and code reads. These operations return
line-based fragments, often prompting additional queries to identify
complete definitions and follow relationships between symbols.
Existing approaches reduce this overhead through context pruning
or structured navigation, but may introduce additional dependencies,
such as auxiliary models or dedicated analysis pipelines.
Moreover, providing navigation tools alone does not ensure their
effective use within existing agent workflows.
We present \tool{}, a symbol-indexed navigation interface that 
connects Language Server Protocol to agents' established workflows.
It augments bash outputs with symbol identifiers that agents can directly use to
retrieve definitions and references. 
Our evaluation shows that 
\tool{} can reduce API cost by 10.1--21.3\% on SWE-bench Multilingual, and 19.8--29.6\% on SWE-QA
while maintaining task performance on both benchmarks by reducing intermediate searches and windowed code reads of text-based exploration.
It also achieves the lowest cost per resolved task against popular open-source tools such as Serena and AiderMap in openhands.
\end{abstract}


%% file: sections/intro.tex
\section{Introduction}

Coding agents are increasingly used in software development, making their execution efficiency an important concern~\citep{robbes2026agentic,murphyhill2026adoption}. These agents inspect repositories, modify code, and execute tests to iteratively resolve engineering tasks~\citep{yang2024sweagent}. Such interactions incur substantial token consumption, with input tokens accounting for much of the cost~\citep{bai2026spend}. When the interaction history retains retrieved code, it is included again in subsequent model inputs, extending its token cost beyond the initial retrieval.
Reducing this overhead while preserving task success is therefore a practical objective for coding agents~\citep{kapoor2024agents}.

\begin{figure}[t]
  \centering
  \includegraphics[width=1\linewidth]{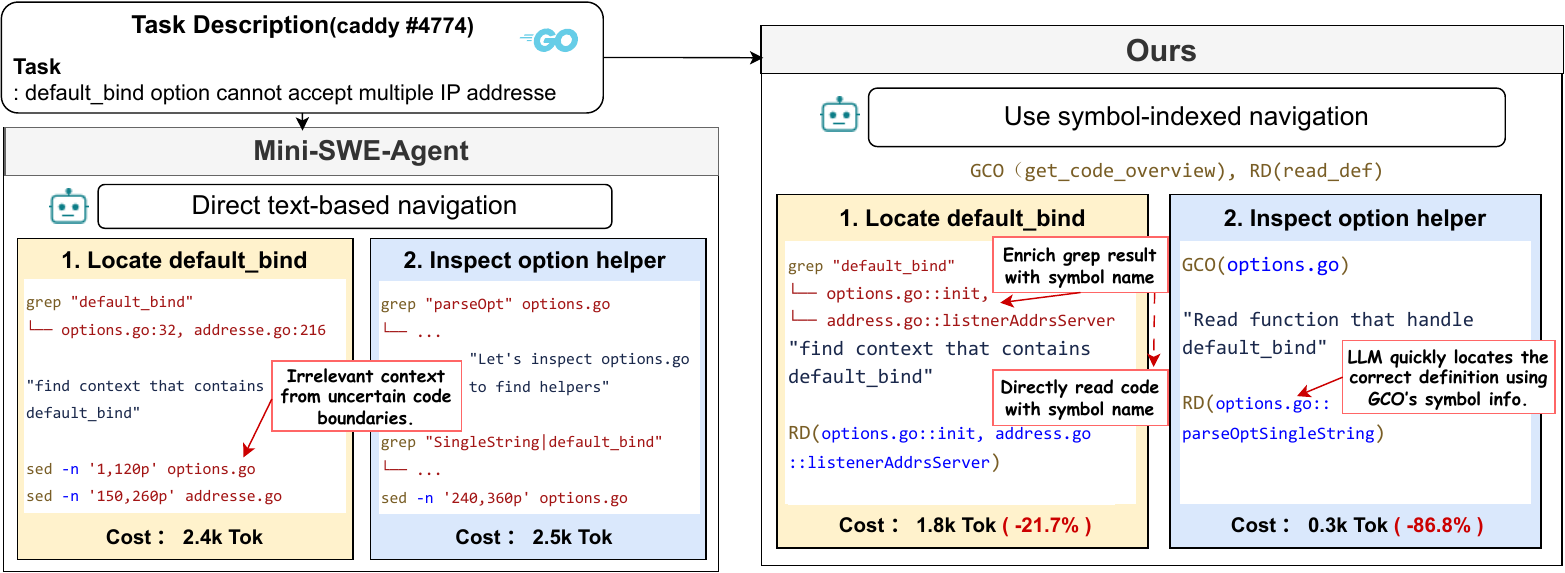}
  \caption{\tool{} reduces exploration tokens by replacing repeated text searches with direct symbol-indexed retrieval.}
  \label{fig:intro-motiv}
\end{figure}

{\bf Problem.}
Traditional agent's
repository exploration introduces unnecessary context because line-based access does not directly expose program structure. Figure~\ref{fig:intro-motiv} illustrates this problem as the agent tries to fix an issue involving accepting multiple IP addresses in the \texttt{default\_bind} option. The agent first searches for the option, then inspects its handler and follows the address-parsing logic across files. At each step, the agent locates candidate lines but leaves the agent to determine which surrounding code to read. The resulting windows can include unrelated code snippets or truncate the target definition, requiring further searches and reads. As a result, the agent repeatedly processes code retrieved merely to establish the boundaries and context of its actual targets.

Existing approaches tried to reduce this overhead by making
code access more selective.
Model-based pruning filters retrieved content using relevance
estimates~\citep{wang2026swepruner,longcodezip2025},
while structured access exposes definitions and relationships
through repository graphs~\citep{chen2025locagent,ouyang2025repograph},
language-server-backed symbol operations~\citep{serena2026}, or compact repository maps~\citep{aider2026}.
However, selective retrieval can require an auxiliary model or language-specific analysis. Even when precise navigation tools are available, agents may continue using familiar shell commands, adding tool calls without replacing existing searches and reads.

{\bf Challenges.}
Reducing code exploration cost in practice requires addressing two challenges.
\textit{First, obtaining focused context introduces additional model or analysis dependencies.} SWE-Pruner requires an auxiliary trained model, while the LocAgent and RepoGraph pipelines primarily target Python and require adaptation for other languages. The challenge is to decrease token cost without training an auxiliary model or developing a separate analysis pipeline for each language. 
\textit{Second, more precise retrieval does not necessarily yield more efficient agent behavior.} Agents autonomously select tools, so a new navigation interface may remain unused or introduce redundant queries alongside familiar shell commands~\citep{yang2024sweagent,xu2026lsp}. The challenge is to make symbol-based retrieval directly usable within existing exploration steps so that retrieval precision translates into fewer unnecessary interactions.

{\bf Approach.}
We introduce \tool{}, a symbol-indexed navigation interface for AI agents that
reuses existing language analysis and connects precise code retrieval
to agents' established exploration workflows.
To address the first challenge, \tool{} obtains symbol outlines,
definitions, and references through the Language Server Protocol (LSP), avoiding a separate analysis
pipeline for each language~\citep{lsp}.
To address the second, \tool{} integrates two mechanisms:
\textit{Symbol-based output enrichment} and \textit{symbol-indexed navigation}.
Symbol-based output enrichment associates code locations in grep results
and traceback outputs with symbol identifiers, providing retrieval guidance.
Symbol-indexed navigation lets agents use these identifiers to
retrieve definitions and references, while file outlines expose
additional symbols for selective inspection.
Together, these mechanisms connect discovery steps to targeted code retrieval, reducing intermediate searches and windowed reads.
As shown in Figure~\ref{fig:intro-motiv}, this workflow can reduce exploration tokens.

We evaluate \tool{} on SWE-bench Multilingual~\citep{swebenchmultilingual} and SWE-QA~\citep{sweqa2026} with three backbone models, DeepSeek-V4-Flash, DeepSeek-V4-Pro, and GPT-5.5.
We compare against SWE-Pruner on both benchmarks and additionally against LocAgent on SWE-QA.
We also compare against Serena and AiderMap using \openhand{} on SWE-bench Multilingual.
In the \mse{} experiments, \tool{} reduces API cost by 10.1--21.3\% while preserving or improving Pass@1 across all three models.
On SWE-QA, it reduces API cost by 19.8--29.6\% across the models, with answer-quality scores above the vanilla agent.
Further analysis shows that Search/read output falls by 17--41\% across these two settings, and \tool{} also achieves the lowest cost per resolved instance compared to renowned open-source symbolic tools in \openhand{} such as Serena and AiderMap across all three models.
Our contributions are as follows:

\begin{itemize}[leftmargin=*]
\item We present \tool{}, which integrates symbol-indexed navigation into the agent's established workflow.
Our source code is available at https://github.com/THU-WingTecher/swelsp.

\item We demonstrate consistent cost savings across two agent
frameworks, three backbone models, and both issue-resolution
and code-QA tasks. Further comparison shows that
\tool{} still achieves a lower cost per resolved task than prominent symbol-based open-source tools with \openhand{}.
\end{itemize}

%% file: sections/background.tex
\section{Background}

\label{sec:background}
{\bf \noindent Repository exploration.}
Coding agents solve software engineering tasks through iterative
tool use and environment
feedback~\citep{yao2023react,yang2024sweagent,wang2025openhands}.
Repository exploration supplies task-relevant context that may
be distributed across files~\citep{zhang2023repocoder}.
To accommodate diverse tasks, agent frameworks such as OpenHands
provide general-purpose navigation interfaces, including line-based read and shell access~\citep{wang2025openhands}.
For repository exploration, these interfaces enable agents to use
utilities such as \texttt{find} to locate files and \texttt{grep}
to search their contents.
Operating on file paths and text patterns without requiring
language-specific parsing, these utilities can be applied across diverse
programming languages and to non-code text such as configuration
files and documentation.
Commercial coding agents, including Claude Code and Cursor,
also provide shell execution alongside dedicated file-search
and reading tools~\citep{anthropic2026claudecode,cursor2026}.

{\bf \noindent Symbol-based retrieval.}
Symbol-based retrieval organizes code access around named program
entities, such as functions and
classes~\citep{zhang2024autocoderover}.
Existing approaches use program structure and dependency relations
to guide code retrieval and
navigation~\citep{cheng2024draco,ouyang2025repograph,chen2025locagent}.
The Language Server Protocol (LSP) provides standardized interfaces
for querying document symbols, definitions, and
references~\citep{lsp}.
These interfaces expose symbol locations and source ranges that
tools can use to retrieve code according to definition boundaries.
We next analyze how window-based and symbol-based retrieval
differ in cumulative input token cost when reading the complete
source of the same target function.

\section{Token Cost of Context Retrieval}
\label{sec:window-retrieval-cost}
{\bf \noindent Setup.}
We compare text-based and symbol-based retrieval for retrieving the complete
source of a target function whose starting position is already known.
Let $L>0$ denote the target's length in code tokens and $p>0$ the initial
context length. We model text-based retrieval as consecutive, non-overlapping
reads of a fixed window of $w>0$ code tokens, beginning at the target's
start. Each read returns a full window, and retrieval stops once the
target is fully covered. Each retrieval round consists of one model
invocation followed by one tool response. To isolate the effect of
windowing, both methods share the same $p$ and add $a>0$ retained non-code
tokens per round, including tool-call messages and response metadata.
We assume that all messages are retained without truncation or compression.
We measure cumulative input tokens through the model invocation that consumes the final retrieval result. Thus, $k$ retrieval rounds require $k+1$ model invocations.

{\bf \noindent Text-based retrieval.}
Retrieving the complete function requires $k=\lceil L/w\rceil$ rounds.
Each round adds $a+w$ tokens to the history. Thus, the input length
after $t$ rounds is
\begin{equation}
P_0=p,
\qquad
P_t=P_{t-1}+a+w=p+t(a+w).
\label{eq:context-growth}
\end{equation}
Summing over the $k+1$ model invocations gives
\begin{equation}
\begin{aligned}
I_{\mathrm{text}}
&=\sum_{t=0}^{k}P_t =\sum_{t=0}^{k}\bigl[p+t(a+w)\bigr] =(k+1)p+\frac{k(k+1)}{2}(a+w).
\end{aligned}
\label{eq:fixed-window-cost}
\end{equation}
The first term accounts for repeated input of the initial context.
The second accounts for the growing history: messages from earlier
retrieval rounds are included in subsequent model invocations.

{\bf \noindent Symbol-indexed retrieval.}
Symbol-based retrieval uses program structure to identify the target's source
range. We consider an operation that, given correct boundary information,
extracts exactly the complete target source in one round. This assumes
that the target fits within the operation's output limit. Its two model
invocations receive $p$ and $p+a+L$ input tokens, respectively, yielding
\begin{equation}
I_{\mathrm{sym}}=p+(p+a+L).
\label{eq:symbolic-retrieval-cost}
\end{equation}

{\bf \noindent Cost comparison.}
Subtracting Eq.~\eqref{eq:symbolic-retrieval-cost} from
Eq.~\eqref{eq:fixed-window-cost}, the excess cumulative input cost of
text-based retrieval is
\begin{equation}
\begin{aligned}
\Delta I
&=I_{\mathrm{text}}-I_{\mathrm{sym}}
=\underbrace{kw-L}_{\text{excess code}}
 +\underbrace{(k-1)(p+a)}_{\text{extra rounds}}
 +\underbrace{\frac{k(k-1)}{2}(a+w)}_{\text{repeated history}}.
\end{aligned}
\label{eq:window-cost-decomposition}
\end{equation}

The first term, $kw-L$, measures code returned outside the target.
Without knowing the target's endpoint, the text-based agent reads a
fixed window; when $L<w$, this introduces $w-L$ unnecessary code tokens
into the model's context. When $L>w$, retrieving the complete function
requires $k>1$ rounds. The second term accounts for the additional
repetitions of the initial context and the non-code overhead introduced
by these extra rounds. The third term captures repeated processing of
previously returned code and non-code messages as the history grows.
Thus, under the stated assumptions, text-based retrieval incurs strictly greater input cost whenever $L\neq w$,
with equality only when the target exactly fills one window ($L=w$).
By returning the complete target in one operation, symbol-based retrieval avoids excess code and the repeated processing caused by additional rounds.

%% file: sections/design.tex

\section{Method}
\label{sec:method}
\begin{figure}[t]
  \centering
  \includegraphics[width=1\linewidth]{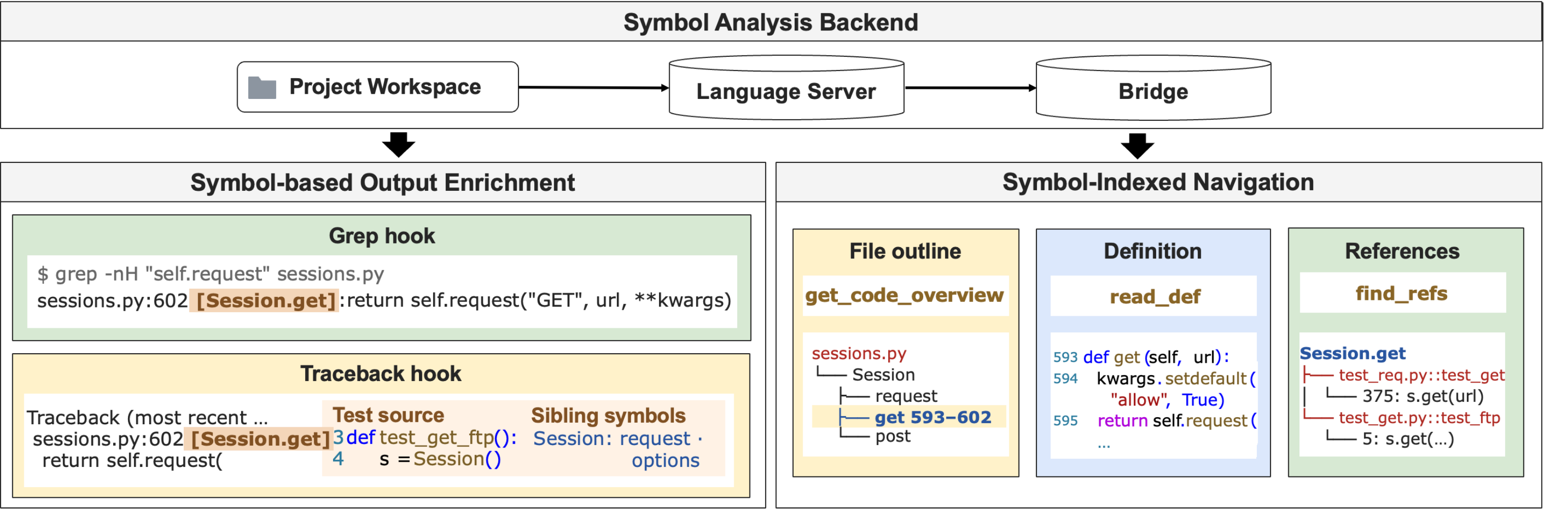}
  \caption{Overview of \tool{}.}
  \label{fig:overview}
\end{figure}

The main goal of \tool{} is to integrate symbol-indexed code navigation into coding agents' existing workflows.
As shown in Figure~\ref{fig:overview}, symbol-based output
enrichment exposes symbols associated with search results and
execution failures, providing inputs for subsequent navigation.
Symbol-indexed navigation uses these symbols to retrieve
definitions and references, while file outlines provide an
additional entry point for discovering candidates.
A language-server bridge resolves the symbols and source
locations used by both components.

\subsection{Symbol Analysis Backend}
\label{sec:backend}

The symbol-analysis backend provides the symbol information used by output enrichment and navigation. It    
obtains symbol hierarchies and source locations from language servers, then uses a bridge to organize them  
into symbol names, source ranges, and enclosing relationships. These representations allow the output hooks 
and navigation tools to refer to the same program entities.
During workspace initialization, \tool{} starts the language server for the workspace project and initializes its repository analysis.
The same language-server session is reused throughout agent
execution.
When source files change, the bridge synchronizes the affected
files with the language server and refreshes their symbol
information before subsequent navigation queries.
This keeps symbol ranges aligned with the updated source
without restarting the language server.

{\bf \noindent Language server responses.}
\tool{} obtains symbol hierarchies, definition targets, and
reference locations from three categories of LSP queries.
Given a file $f$, \texttt{textDocument/documentSymbol} can return a hierarchy of \texttt{DocumentSymbol} records or a flat list of \texttt{SymbolInformation} records.
We describe symbol resolution using the hierarchical form below.
We represent each symbol as
$
s =
\bigl(
f,n,\kappa,
\mathrm{loc}_{\mathrm{start}},
\mathrm{loc}_{\mathrm{end}},
\mathcal{S}
\bigr)
$
where $n$ is the scoped name path, $\kappa$ its kind,
$\mathcal{S}$ its child symbols, and
$(\mathrm{loc}_{\mathrm{start}},
\mathrm{loc}_{\mathrm{end}})$ its complete source
extent.
The name path includes enclosing symbols, such as \texttt{ClassName/method1}, so that methods with the same name in different classes can be distinguished.
Together, the file path $f$ and name path $n$ form the symbol address used by the navigation tools.
A \texttt{DocumentSymbol} record also provides a selection range, typically identifying the symbol's name. We retain this range to obtain an identifier position for subsequent LSP queries.

The other two queries take a source position as input.
Given a file--position pair
$(f_{\mathrm{in}},\mathrm{loc}_{\mathrm{in}})$,
\texttt{textDocument/definition} returns the corresponding definition locations.
These locations identify navigation targets but need not delimit their complete source bodies, requiring post-processing.
Given the same form of input,
\texttt{textDocument/references} returns the locations that the language server resolves as references to the same program entity.
The bridge uses these locations to recover the surrounding symbol context.
When a query finds no target, it returns no locations.

{\bf \noindent Bridge.}
The bridge interprets these raw responses through two
operations: \textbf{(1)} hierarchy traversal and \textbf{(2)} location-to-symbol mapping.
Together, these operations connect the location-centered
responses produced for IDE navigation to the symbol-level context
consumed by the agent.

\textit{Hierarchy traversal.}
Given the root symbols returned for a file $f$, the bridge
recursively traverses each child
$s'\in\mathcal{S}(s)$ and retains the resulting parent--child
relationships.
Traversal continues until
$\mathcal{S}(s)=\varnothing$.
The resulting tree preserves symbol names, kinds, source extents,
and nesting relationships, and can therefore be presented as a
file outline without including implementation bodies.

\textit{Location-to-symbol mapping.}
Given a source location $\ell$ in file $f$, the bridge obtains
the array of symbols under $f$ through
\texttt{textDocument/documentSymbol}.
It selects a top-level symbol $s$ whose source extent
$[
\mathrm{loc}_{\mathrm{start}}(s),
\mathrm{loc}_{\mathrm{end}}(s)
\bigr
)$
contains $\ell$.
The bridge then recursively descends into a child
$s'\in\mathcal{S}(s)$ 
whose source ranges contain $\ell$
It returns the enclosing symbol reached
by this.

\subsection{Symbol-based Output Enrichment}
\label{sec:output-enrichment}

Symbol-based output enrichment turns locations reported in shell
output into entry points for symbol-indexed navigation.
Implemented as post-execution hooks in the agent harness, it
augments text-search results and tracebacks with symbol information
before they are returned to the agent.
This exposes symbol-based navigation targets where the agent would
otherwise perform additional searches.

{\bf \noindent Hook design.}
After each Bash action, the harness evaluates the activation
conditions of the available enrichment hooks.
The search-result hook is activated when the command invokes a
supported text-search utility, such as \texttt{grep} or
\texttt{rg}.
The traceback hook is activated when the command output matches
a supported traceback format.
Both hooks proceed only when the output is nonempty and contains
at least one parseable file-and-line location
$(f,\mathrm{loc})$ pointing to a supported source file.

{\bf \noindent Search result hook.}
The search-result hook turns text matches into entry points for
symbol-indexed navigation.
Before a search result is returned to the agent, the hook
extracts the file and line number from each matched line,
resolves its smallest enclosing symbol $s$, and appends the
 name $n(s)$ to the original location.
For example, it transforms
\texttt{src/foo.py:42} into
\texttt{src/foo.py:42::method1}.
The enriched result preserves the original result while
exposing the symbol address $(f,n(s))$, which can be passed
directly to the symbol-indexed navigation tools.

{\bf \noindent Traceback hook.}
The traceback hook shortens the transition from an execution
failure to its relevant source context.
It parses file-and-line locations from the traceback and applies
the same location-to-symbol mapping used by the search-result
hook.
Each resolved frame is annotated with the name of its smallest
enclosing symbol.
In addition to annotation, the hook retrieves the complete
definitions of symbols containing a reported failure location, including
the failing test and the method containing the reported failure
location.
The resulting output combines frame locations with symbol addresses and available source context, allowing the agent to inspect the failure and continue navigation from those addresses.
These additions let the agent inspect the immediate failure
context and reuse the exposed symbol names for subsequent
navigation without translating traceback lines into separate
search and source-reading actions.

\subsection{Symbol-indexed Navigation}
\label{sec:symbol-navigation}

Symbol-indexed navigation exposes the backend's interpreted
structures through three agent-invoked tools.
These tools map source files and symbol names to file outlines,
complete definitions, and reference locations.
Because the tools and output hooks use the same file paths $f$
and symbol names $n$, a symbol exposed by one component can be
used directly as input to another.

{\bf \noindent File outline.}
\texttt{get\_code\_overview} maps a source file $f$ to its symbol
tree.
Using the hierarchy traversal, it returns symbol names, source extents,
and nesting relationships without returning implementation bodies.
The outline lets the agent discover candidate symbols and select
one by name before retrieving its definition or references,
avoiding an initial read of the entire file.

{\bf \noindent Definition.}
\texttt{read\_def} retrieves source definitions for a symbol name path $n$.
Given $n$ and an optional file constraint $f$, the bridge resolves matching symbols and their source ranges.
For each matching symbol $s$, the runtime reads the source range
$[\mathrm{loc}_{\mathrm{start}}(s),\mathrm{loc}_{\mathrm{end}}(s))$
from its local source file and returns the definition with its location.
The name path may come from a file outline, an enriched shell result, or another navigation result.
Combining symbol lookup and source reading in one tool call avoids repeated adjustment of line-based reading windows.
For a single resolved target whose body fits the output budget, this operation corresponds to the one-call retrieval of $L$ code tokens assumed in Eq.~\eqref{eq:symbolic-retrieval-cost}.

{\bf \noindent Reference.}
\texttt{find\_refs} maps a symbol name $n$ to its semantic
reference locations.
Given $n$ and an optional file constraint $f$, the tool resolves
the target symbol and uses a position on its identifier token to
query \texttt{textDocument/references}.
Unlike text search, these results represent occurrences resolved
by the language server as references to the same program entity.
The bridge applies this location-to-symbol mapping to each reference location and groups the results by file and enclosing symbol.
Each result retains the original usage location together with the
name of the code entity containing that usage.
These names provide targets for subsequent definition retrieval,
allowing the agent to inspect callers without
independently searching for the code surrounding every reference.

The navigation tools do not impose a fixed exploration sequence.
The agent determines which symbol to investigate and whether to
inspect its definition, references, or surrounding file structure.
Appendix~\ref{app:workflow-cases} presents representative agent
trajectories showing how file outlines, enriched shell outputs,
definition retrieval, and reference lookup compose during
repository exploration.

%% file: sections/evaluation.tex
\definecolor{ohVanilla}{HTML}{222222}
\definecolor{ohLSPSearch}{HTML}{0077BB}
\definecolor{ohSerena}{HTML}{228833}
\definecolor{ohAiderMap}{HTML}{AA4499}

\section{Experiments}
Our experiments show that \tool{} reduces task cost and
the context returned during code exploration.
We examine these benefits through task performance,
estimated API cost, and search/read tool output.
We further compare \tool{} with widely used open-source
symbol-based tools to assess whether its efficiency gains
extend beyond research baselines. 
Finally, we investigate the relative contributions of
its individual components to the overall efficiency gains.
We study three questions:
\textbf{(RQ1)} Does \tool{} reduce task cost while preserving task performance?
\textbf{(RQ2)} Does \tool{} reduce the context returned by search/read tools during code exploration?
\textbf{(RQ3)} Does \tool{} offer efficiency gains over widely used open-source symbol-based tools such as Serena and AiderMap?
\textbf{(RQ4)} What are the relative contributions of the two hooks and navigation tools to \tool{}'s efficiency gains?
Additional analyses of cases studies and runtime overhead are provided in Appendices~\ref{app:workflow-cases} and~\ref{app:overhead}.


{\bf \noindent Benchmarks.}
We evaluate \tool{} on two repository-level tasks: SWE-bench Multilingual~\citep{swebenchmultilingual} for
issue fixing and SWE-QA~\citep{sweqa2026} for code question answering.
For SWE-bench Multilingual, we use all 300 instances.
Following the benchmark selection of
SWE-Pruner~\citep{wang2026swepruner}, we use 144 questions
from three Python repositories: Streamlink, Reflex, and
Conan. For evaluation of SWE-QA, we strictly follow the benchmark's official instructions. 

{\bf \noindent Agents and research baselines.}
We compare \tool{} with the vanilla agents and SWE-Pruner, which conduct code pruning with a lightweight model, 
using Mini-SWE-Agent~\citep{yang2024sweagent} on SWE-bench Multilingual and OpenHands~\citep{wang2025openhands} on SWE-QA.
On SWE-QA, we also compare with  LocAgent~\citep{chen2025locagent}, which uses code graph for localization.

{\bf \noindent Comparison with open-source tools.}
To assess whether \tool{} offers efficiency benefits beyond
existing structured code access, we compare it with Serena~\citep{serena2026}
and Aider's repository-map component (AiderMap)~\citep{aider2026}.
This comparison uses OpenHands on the same 300 SWE-bench Multilingual instances, with vanilla OpenHands included as a baseline. We follow the official installation instructions for Serena
and AiderMap and retain their default tool configurations,
without task- or model-specific tuning.

{\bf \noindent Models and prompting.}
We evaluate three backbone models,
DeepSeek-V4-Flash (version 0731), DeepSeek-V4-Pro (version 0813), and GPT-5.5,
referred to as \dsflash{}, \dsdpro{}, and \gpt{} in tables and figures.
For issue-resolution tasks, we add an instruction prohibiting agents from retrieving existing upstream solutions through GitHub or external APIs, addressing one route to benchmark leakage~\citep{rewardhacking,adams2026benchmarkhacking}.
Appendix~\ref{sec:experiment-details} presents the instance template and this restriction.
We retain the default settings for temperature, reasoning effort, and all other parameters.

{\bf \noindent Evaluation metrics.}
For SWE-bench, we report Pass@1, the percentage of instances
resolved in one attempt.
For SWE-QA, we retain the benchmark's default LLM judge,
DeepSeek-V3 (0324), which evaluates answers against references
on correctness, completeness, clarity, relevance, and reasoning
(1--10 each). We report the mean across criteria and judged answers.
All methods use the same evaluation configuration.
Efficiency metrics include interaction rounds, total and
cache-miss tokens, estimated API cost (\$), and cost per
resolved instance (\$).
Table annotations report relative percentage changes for
efficiency metrics, percentage-point differences for Pass@1,
and absolute differences for judge scores, using vanilla as
the reference unless otherwise specified.
Arrows indicate change direction; green and red denote
improvement and degradation.
Arrows(\textcolor{red}{$\downarrow$}\textcolor{colorsave}{$\uparrow$} ) indicate change direction compared to vanilla agent.

\subsection{Comparison of Cost Saving (RQ1)}
\label{sec:task-cost-performance}
Across two tasks, two agent harnesses, and three backbone models,
\tool{} consistently lowers API cost by 10.1--29.6\% without degrading
task performance.

\input{tabs/mainexp}
As shown in Table~\ref{tab:main-results}, \tool{} reduces API cost by
10.1--21.3\% while preserving Pass@1 on all three models,
and achieves the lowest cost per resolved instance in every setting.
By resolving search hits directly to targeted definitions and references,
\tool{} cuts the code agents retrieve and carry forward, reducing tokens
by 5.7--21.5\% (and rounds from 78.7 to 59.3 with \dsflash).
Its savings are also more stable than SWE-Pruner's, which drop to 0.9\%
on \gpt{}. Although SWE-Pruner attains higher Pass@1 with \dsflash,
\tool{} remains cheaper per resolved instance.

\input{tabs/sweqa_tab}
On SWE-QA (Table~\ref{tab:swe-qa}), \tool{} is the only configuration
that lowers cost, reducing it by 19.8--29.6\% while improving judge
scores over vanilla. In contrast, SWE-Pruner and LocAgent increase cost by
up to 29.2\% and 132.3\%, respectively.
The case of GPT-5.5 illustrates that token savings need not require fewer
interaction rounds. \tool{} takes an average of 1.9 rounds more,
yet reduces total tokens by 0.8\% and cache-miss tokens by 28.9\%, resulting in 19.8\% API cost savings.
This pattern is consistent with more selective code retrieval
reducing the context carried through the interaction history,
offsetting the overhead of additional rounds.
The savings exceed those in issue resolution for every model, likely
because QA centers on retrieving code rather than
editing and testing, making search and read a larger share of the workflow.
For complete five crietrion scores, refer Table~\ref{tab:sweqa-criteria}.

\subsection{Comparison of Code Exploration Cost (RQ2)}
\label{sec:retrieved-context}
Beyond end-to-end cost, we examine where the savings originate.
\tool{} reduces the context returned during code exploration, and
this reduction grows with repository size.

\begin{figure}[t]
  \centering
  \begin{subfigure}[t]{0.71\linewidth}
    \centering
    \includegraphics[width=\linewidth]{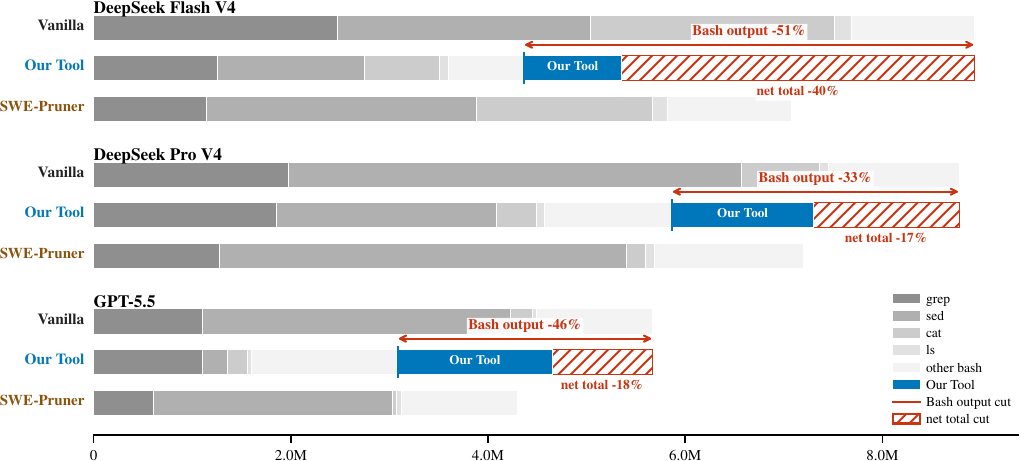}
    \caption{SWE-Multilingual}
    \label{fig:mse-read-search}
  \end{subfigure}
  \hfill
  \begin{subfigure}[t]{0.28\linewidth}
    \centering
    \includegraphics[width=\linewidth]{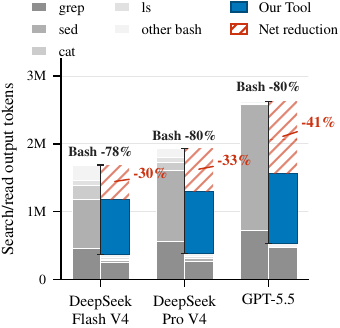}
    \caption{SWE-QA}
    \label{fig:sweqa-read-search}
  \end{subfigure}
\caption{
Output token breakdown of search/read tools.
Gray segments represent outputs from shell-based search/read commands, while blue segments represent outputs
from \tool{}. It includes output added by the enrichment hooks,
including source code injected by the traceback hook.
}
\label{fig:tool-token-breakdown}
  \label{fig:read-search-input-tokens}
\end{figure}

{\bf \noindent Search/read tool output.}
Figure~\ref{fig:tool-token-breakdown} breaks down search/read tool
output in agent trajectories. \tool{} takes over much of shell-based
retrieval, cutting shell output by 33--51\% on SWE-bench and
78--80\% on SWE-QA; after counting \tool{}'s own output, the net
reduction remains 17--40\% and 30--41\%, respectively.
This matches Eq.~\eqref{eq:window-cost-decomposition}: returning only
the target symbol avoids code outside it, and because less code
enters the history, every later turn also reprocesses fewer tokens.
Figure~\ref{fig:swe-qa-full-output} includes LocAgent in the
SWE-QA comparison.

\smallskip
\noindent\begin{minipage}{\linewidth}
\begin{minipage}[t]{0.60\linewidth}
\vspace{0pt}
{\bf \noindent Savings grow with repository size.}
Figure~\ref{fig:loc-saving-relation} shows that search/read savings
tend to increase with repository size.
In larger repositories, a text-based code search matches more near-miss
candidates, so conventional agents need more retrieval rounds, whose
cost grows as described at \eqref{eq:fixed-window-cost}. 
Meanwhile, symbol-based navigation resolves a definition or its references
in a single call regardless of repository size, so its advantage widens
as the search space grows.
This trend is descriptive, since repository size also varies with
language and task difficulty.
\end{minipage}\hfill
\begin{minipage}[t]{0.37\linewidth}
\vspace{0pt}
\centering
\includegraphics[width=\linewidth]{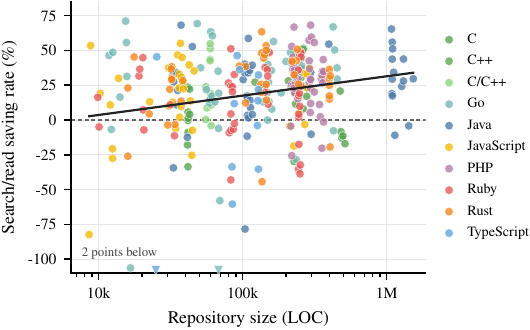}
\captionof{figure}{Savings vs.\ repository size.}
\label{fig:loc-saving-relation}
\end{minipage}
\end{minipage}
\smallskip

\input{tabs/opensourcetools.tex}
\subsection{Comparison with Widely Used Symbol-based Tools (RQ3)}
\label{sec:symbol-tool-comparison}
We next ask whether \tool{} retains its advantage over widely used
open-source symbol-based tools for agents.
Serena~\citep{serena2026} exposes LSP-based code operations, and
Aider~\citep{aider2026} builds repository maps from code structure,
with about 29.6k and 49.1k GitHub stars, respectively.
We integrate Serena and Aider's repository-map component (AiderMap)
into OpenHands and evaluate them on SWE-bench Multilingual.
We use OpenHands instead of \mse{} because integrating these tools
into \mse{} would require modifying its source code.

As shown in Figure~\ref{fig:openhands-symbol-comparison}(a), \tool{}
achieves the lowest token usage, API cost, and cost per resolved
instance for every model, reducing cost per resolved instance by
12.6--25.5\% relative to vanilla while keeping Pass@1 changes range from --1.3 to +4.7 percentage points relative to vanilla.
Serena and AiderMap instead increase tokens and API
cost in all three settings, although they attain higher Pass@1
with \dsflash.
Figure~\ref{fig:openhands-symbol-comparison}(b) explains this gap.
Serena and AiderMap add symbol-level context on top of shell search
and reads rather than replacing them, so their total search/read
output matches or exceeds vanilla. \tool{} instead replaces much of
the shell output while keeping its own output small, cutting combined
search/read output by 20--27\%. Its search-result annotations expose
symbol addresses that let agents fetch targeted definitions and
references directly, skipping later text searches and windowed reads.
The advantage thus comes not from providing program structure alone,
but from letting symbol retrieval substitute for text exploration
instead of adding to it.

%% file: tabs/mainexp.tex
\begin{table}[h]
\centering
\caption{
Efficiency comparison on SWE-bench Multilingual.
}
\label{tab:main-results}
\resizebox{\textwidth}{!}{%

\begin{tabular}{lcccccc}
\toprule
\textbf{Agent} & \textbf{Rounds} & \textbf{Pass@1} & \textbf{Tokens} & \textbf{Cache-miss} & \textbf{Cost (\$)} & \textbf{Cost/Resolved (\$)} \\
\midrule
\mse (\dsflash) & 78.7 & 70.7 & 10.609\,M & 0.158\,M & 0.093 & 0.131 \\
\quad + \pruner & 75.4 & \textbf{74.0}\rategain{3.3} & 9.088\,M\toksave{14.3} & 0.153\,M\toksave{2.8} & 0.080\costsave{13.3} & 0.109\costsave{17.2} \\
\quad + \tool & \textbf{59.3} & 71.0\rategain{0.3} & \textbf{8.329\,M}\toksave{21.5} & \textbf{0.128\,M}\toksave{18.7} & \textbf{0.073}\costsave{21.3} & \textbf{0.103}\costsave{21.6} \\
\midrule
\mse (\dsdpro) & 45.9 & 73.3 & 3.272\,M & 0.101\,M & 0.152 & 0.207 \\
\quad + \pruner & \textbf{43.0} & 70.0\rateloss{3.3} & \textbf{2.531\,M}\toksave{22.7} & 0.087\,M\toksave{14.2} & 0.125\costsave{17.4} & 0.179\costsave{13.5} \\
\quad + \tool & 45.1 & \textbf{75.0}\rategain{1.7} & 2.676\,M\toksave{18.2} & \textbf{0.083\,M}\toksave{17.9} & \textbf{0.123}\costsave{18.7} & \textbf{0.164}\costsave{20.6} \\
\midrule
\mse (\gpt) & \textbf{18.9} & 71.7 & 0.417\,M & 0.029\,M & 0.525 & 0.733 \\
\quad + \pruner & 20.9 & 71.7\nochange{0.0} & 0.394\,M\toksave{5.4} & \textbf{0.026\,M}\toksave{11.0} & 0.521\costsave{0.9} & 0.727\costsave{0.9} \\
\quad + \tool & 19.8 & \textbf{72.7}\rategain{1.0} & \textbf{0.393\,M}\toksave{5.7} & 0.027\,M\toksave{8.3} & \textbf{0.472}\costsave{10.1} & \textbf{0.650}\costsave{11.4} \\
\bottomrule
\end{tabular}

}
\end{table}

%% file: tabs/sweqa_tab.tex
\newcommand{\sweqa}{SWE-QA}

\begin{table}[h]
\centering
\caption{Efficiency comparison on SWE-QA. 
}
\label{tab:swe-qa}
\resizebox{0.85\linewidth}{!}{%

\begin{tabular}{lccccc}
\toprule
\textbf{Agent} & \textbf{Rounds} & \textbf{Judge} & \textbf{Tokens} & \textbf{Cache-miss} & \textbf{Cost (\$)} \\
\midrule
\openhand{} (\dsflash) & 25.1 & 8.93 & 0.349\,M & 0.017\,M & 0.0035 \\
\quad + \pruner & 23.5 & 8.72\rateloss{0.2} & 0.406\,M\tokinc{16.4} & 0.022\,M\tokinc{28.5} & 0.0041\costinc{18.2} \\
\quad + \locagent & 22.7 & 8.99\rategain{0.1} & 0.813\,M\tokinc{133.2} & 0.044\,M\tokinc{157.4} & 0.0081\costinc{132.3} \\
\quad + \tool & \textbf{17.5} & \textbf{9.17}\rategain{0.2} & \textbf{0.235\,M}\toksave{32.5} & \textbf{0.014\,M}\toksave{16.0} & \textbf{0.0024}\costsave{29.6} \\
\midrule
\openhand{} (\dsdpro) & 15.9 & 8.76 & 0.251\,M & 0.018\,M & 0.017 \\
\quad + \pruner & 18.4 & 9.27\rategain{0.5} & 0.334\,M\tokinc{32.9} & 0.024\,M\tokinc{29.1} & 0.022\costinc{29.2} \\
\quad + \locagent & 14.8 & \textbf{9.38}\rategain{0.6} & 0.420\,M\tokinc{67.1} & 0.033\,M\tokinc{82.4} & 0.029\costinc{68.7} \\
\quad + \tool & \textbf{12.4} & 9.37\rategain{0.6} & \textbf{0.167\,M}\toksave{33.4} & \textbf{0.015\,M}\toksave{17.5} & \textbf{0.014}\costsave{20.2} \\
\midrule
\openhand{} (\gpt) & \textbf{8.3} & 9.04 & 0.145\,M & 0.024\,M & 0.220 \\
\quad + \pruner & 11.9 & \textbf{9.30}\rategain{0.3} & 0.192\,M\tokinc{31.8} & 0.023\,M\toksave{4.4} & 0.251\costinc{13.7} \\
\quad + \locagent & 10.4 & 9.26\rategain{0.2} & 0.229\,M\tokinc{57.5} & 0.034\,M\tokinc{43.6} & 0.299\costinc{35.6} \\
\quad + \tool & 10.2 & 9.23\rategain{0.2} & \textbf{0.144\,M}\toksave{0.8} & \textbf{0.017\,M}\toksave{28.9} & \textbf{0.177}\costsave{19.8} \\
\bottomrule
\end{tabular}

}
\end{table}

%% file: tabs/opensourcetools.tex
\begin{figure}[!h]
\centering
\begin{minipage}[t]{0.60\linewidth}
\vspace{0pt}
\centering
{\small\textbf{(a) Task performance and cost}}\par\vspace{5pt}
\setlength{\tabcolsep}{3pt}
\renewcommand{\arraystretch}{1.15}
\resizebox{\linewidth}{!}{\input{tabs/openhands_swe_result.tex}}
\end{minipage}\hfill
\begin{minipage}[t]{0.385\linewidth}
\vspace{0pt}
\centering
{\small\textbf{(b) Search/read output}}\par\vspace{5pt}
\includegraphics[width=\linewidth]{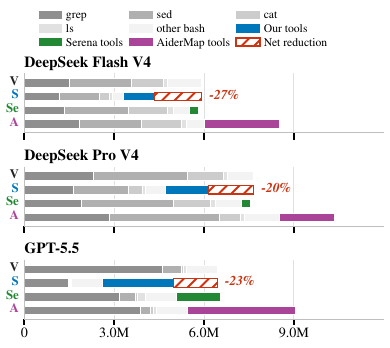}
\end{minipage}
\caption{Comparison with widely used tools, showing (a) overall result and (b) search/read output.
\textcolor{ohVanilla}{V}, \textcolor{ohLSPSearch}{S},
\textcolor{ohSerena}{Se}, and \textcolor{ohAiderMap}{A} denote vanilla,
\tool{}, Serena, and AiderMap.
}
\label{fig:openhands-symbol-comparison}
\end{figure}

%% file: tabs/openhands_swe_result.tex
\begin{tabular}{lcccc}
\toprule
\textbf{Agent} & \textbf{Pass@1} & \textbf{Tokens} & \textbf{Cost} & \textbf{Cost/Resolved} \\
\midrule
OpenHands (\dsflash) & 45.3 & 3.212\,M & 0.032 & 0.071 \\
\quad + \tool & 46.7\rategain{1.3} & \textbf{2.874\,M\toksave{10.5}} & \textbf{0.029\costsave{10.0}} & \textbf{0.062\costsave{12.6}} \\
\quad + Serena & \textbf{48.7\rategain{3.3}} & 3.699\,M\tokinc{15.1} & 0.037\costinc{13.9} & 0.075\costinc{6.1} \\
\quad + AiderMap & \textbf{48.7\rategain{3.3}} & 4.890\,M\tokinc{52.2} & 0.047\costinc{44.5} & 0.096\costinc{34.6} \\
\midrule
OpenHands (\dsdpro) & 63.3 & 3.977\,M & 0.190 & 0.300 \\
\quad + \tool & \textbf{68.0\rategain{4.7}} & \textbf{2.875\,M\toksave{27.7}} & \textbf{0.152\costsave{20.0}} & \textbf{0.224\costsave{25.5}} \\
\quad + Serena & 66.3\rategain{3.0} & 4.233\,M\tokinc{6.4} & 0.199\costinc{4.7} & 0.300\costsave{0.1} \\
\quad + AiderMap & 60.3\rateloss{3.0} & 4.950\,M\tokinc{24.4} & 0.204\costinc{7.1} & 0.338\costinc{12.4} \\
\midrule
OpenHands (\gpt) & \textbf{74.7} & 0.715\,M & 0.668 & 0.895 \\
\quad + \tool & 73.3\rateloss{1.3} & \textbf{0.563\,M\toksave{21.3}} & \textbf{0.548\costsave{18.0}} & \textbf{0.748\costsave{16.5}} \\
\quad + Serena & 74.3\rateloss{0.3} & 1.051\,M\tokinc{47.1} & 0.896\costinc{34.1} & 1.206\costinc{34.7} \\
\quad + AiderMap & 73.3\rateloss{1.3} & 0.979\,M\tokinc{37.1} & 0.851\costinc{27.3} & 1.160\costinc{29.6} \\
\bottomrule
\end{tabular}

%% file: sections/ablation.tex
\section{Ablation Study (RQ4)}
\label{app:ablation}
\suppressfloats[t]

We examine the contributions of two output-enrichment mechanisms
on SWE-bench Multilingual with \mse{}.
We select \dsflash{} and \gpt{} because their vanilla token usage
differs by about $25\times$ (10.61\,M vs.\ 0.417\,M tokens per instance).
We compare four configurations:
\begin{itemize}[leftmargin=*,nosep]
  \item \textbf{Vanilla:} \mse{} with shell-based code navigation.
  \item \textbf{Nav-only:} \tool{} navigation tools without output enrichment.
  \item \textbf{Nav+Grep:} Nav-only with symbol addresses annotated in grep outputs.
  \item \textbf{Full \tool{}:} Nav+Grep with automatic function-body attachment after failures.
\end{itemize}

\begin{table}[!htbp]
\centering
\caption{Component-level ablation on SWE-bench Multilingual with \mse{}.}
\label{tab:mse-ablation}
\input{tabs/mse_ablation_main}
\end{table}

\noindent\textbf{Results.}
As shown in Table~\ref{tab:mse-ablation}, output enrichment
improves task performance and reduces cost per resolved task
across both models.

Navigation tools alone do not guarantee better performance.
Compared with Vanilla, Nav-only reduces Pass@1 by
5.0 and 4.7 percentage points for \dsflash{} and \gpt{},
respectively.
It also increases token usage by 17.5\% for \dsflash{},
while reducing it by 5.5\% for \gpt{}.
These results suggest that symbolic navigation tools alone
do not ensure effective code exploration.

Both grep annotations and adding function bodies improve agent's efficiency.
Adding grep annotations reduces token usage by
19.7\% and 8.4\% for \dsflash{} and \gpt{}, respectively,
while improving Pass@1 by 2.0 and 1.3 percentage points
over Nav-only.
By exposing symbol addresses in grep outputs,
the agent can use symbolic navigation within its
existing search workflow, reducing retrieval overhead.
Automatically attaching function bodies after failures
further improves Pass@1 by 3.3 and 4.4 percentage points.
For \dsflash{}, token usage also decreases by 16.8\%.
For \gpt{}, token usage increases from 0.360M to 0.393M,
but cost per resolved task decreases from \$0.677 to \$0.650.
Our trajectory analysis suggests that the additional context
supports further code exploration, partly offsetting
the token savings from more targeted retrieval.

Overall, Full \tool{} achieves the highest Pass@1
and lowest cost per resolved task for both models,
reducing cost per resolved task by 38.0\% and 8.4\%
relative to Nav-only, respectively.
These results show that grep annotations improve retrieval
efficiency, while automatic failure-context delivery
provides additional gains in task resolution.

%% file: tabs/mse_ablation_main.tex

\begin{tabular}{llccc}
\toprule
Model & Configuration & Pass@1 $\uparrow$
& Tokens/task $\downarrow$ & Cost/resolved $\downarrow$ \\
\midrule
\multirow{4}{*}{\dsflash{}}
& Vanilla      & 70.7\% & 10.610M & \$0.131 \\
& Nav-only     & 65.7\% & 12.464M & \$0.166 \\
& Nav+Grep     & 67.7\% & 10.005M & \$0.135 \\
& Full \tool{} & \textbf{71.0\%}
               & \textbf{8.329M} & \textbf{\$0.103} \\
\midrule
\multirow{4}{*}{\gpt{}}
& Vanilla      & 71.7\% & 0.417M & \$0.733 \\
& Nav-only     & 67.0\% & 0.393M & \$0.710 \\
& Nav+Grep     & 68.3\% & \textbf{0.360M} & \$0.677 \\
& Full \tool{} & \textbf{72.7\%}
               & 0.393M & \textbf{\$0.650} \\
\bottomrule
\end{tabular}

%% file: sections/related_work.tex
\section{Related Work}
Prior work lowers the cost of repository exploration by trimming
retrieved text, locating code through program structure, or exposing
structure through additional agent tools.

{\bf \noindent Reducing exploration context.}
SWE agents gather context through iterative search and reading~\citep{yang2024sweagent,wang2025openhands,xia2024agentless}, and retrieved text is re-sent with every later model call~\citep{bai2026spend,salim2026tokenomics}.
Prior work reduces this cost after retrieval by pruning or compressing tool output~\citep{wang2026swepruner,longcodezip2025} or by masking, summarizing, or learning to manage the interaction history~\citep{lindenbauer2025complexity,liu2026context,gao2026swe}.
These methods select from text already fetched, so the extra rounds needed to reach it remain.
\tool{} instead changes what is fetched, returning definitions and references at symbol boundaries.

{\bf \noindent Structured retrieval and localization.}
Another line of work uses program structure to find code precisely, including cross-file retrieval for completion~\citep{zhang2023repocoder,ding2024cocomic,wu2024repoformer,liu2024graphcoder} and localization over code graphs, or dense indexes for issue resolution~\citep{zhang2024autocoderover,ouyang2025repograph,chen2025locagent,liu2025codexgraph,jiang2025issue,yu2025orcaloca}.
These approaches build and maintain their own representation behind a separate query interface, often for a single language.
Language servers have also been used as a static-analysis backend, but mainly to guide specific purposes of task completion such as unit test generation~\citep{agrawal2023mgd,lspraggogwi,lspaigo}.
Serena and Aider's repository map expose program structure through additional tools~\citep{serena2026,aider2026}, yet agents may keep relying on lexical search when such tools are available~\citep{xu2026lsp}, and both tools increase cost in our evaluation (Section~\ref{sec:symbol-tool-comparison}).
\tool{} reuses these language server, but with symbol-based output enrichment making symbol-indexed retrieval the default exploration step rather than an optional tool.


%% file: sections/conclusion.tex
\section{Conclusion}
We presented \tool{}, a symbol-indexed navigation interface that reuses existing language servers.
It connects code locations in search results and tracebacks to symbols that agents can use to retrieve definitions and references, reducing the need for intermediate searches and window adjustments.
Under a fixed-window retrieval model, our analysis identifies input-token overhead from excess code, additional retrieval rounds, and repeated processing of retained history.
On SWE-bench Multilingual, \tool{} reduces estimated API cost by 10.1--21.3\% while preserving or improving Pass@1 across all three models.
On SWE-QA, it reduces cost by 19.8--29.6\% with answer-quality scores above vanilla.
Compared with the widely adopted Serena and AiderMap, which increase cost, \tool{} achieves the lowest cost per resolved instance.
These results suggest that efficient agents need symbol-based retrieval to replace text exploration rather than add to it.

%% file: appendices/implementation.tex
\section{System Architecture}
\label{app:implementation}

\begin{figure}[!htbp]
\centering
\includegraphics[width=1\linewidth]{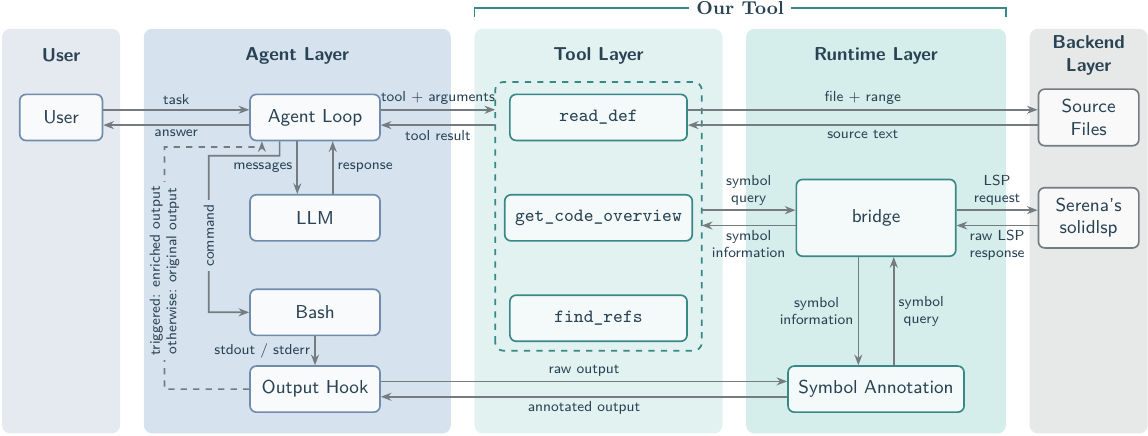}
\caption{System architecture of \tool{}, showing the navigation path
through the Tool Layer and the annotation path through the Output Hook.
Other tool calls and direct code edits are omitted for simplicity.}
\label{fig:symcli-implementation}
\end{figure}

\tool{} connects agent exploration to program symbols through two paths: explicit navigation calls and automatic annotation of shell output.
Figure~\ref{fig:symcli-implementation} organizes them into four layers.
The Agent Layer runs the interaction loop, the Tool Layer exposes navigation operations, the Runtime Layer processes symbol queries and annotations, and the Backend Layer provides analysis results through LSP and source files.

In the navigation path, the agent invokes a tool with its arguments.
\texttt{get\_code\_overview} returns a file outline, \texttt{read\_def} retrieves symbol definitions, and \texttt{find\_refs} returns reference locations with their enclosing symbol context.
The LSP bridge converts document-symbol records and source locations into symbol names and ranges that the tools can use.
For \texttt{read\_def}, the runtime first obtains the matching symbol's file and range, then reads that range directly from the local source file.

In the annotation path, the Output Hook checks the host integration's annotation conditions after each Bash command.
If they are not met, it returns the original output unchanged.
Otherwise, Symbol Annotation maps the reported source locations to symbol context, and the hook returns the enriched output, exposing addresses for later navigation without a separate request.

We reuse only Serena's \texttt{solidlsp} layer~\citep{serena2026}, which launches language servers and relays LSP requests and responses.
All other components are our own, including the bridge in Section~\ref{sec:backend}, the navigation tools and their descriptions, the symbol-address format, result formatting, and the output hooks.

%% file: appendices/cases.tex
\section{Case Studies}
\label{app:workflow-cases}

We use recorded agent trajectories to illustrate how \tool{} reduces tool output during code navigation.
Each figure states the task and the information available at the start of the excerpt, then compares conventional navigation on the left with \tool{} on the right.
We align the excerpts by information goal and report output tokens for the illustrated navigation steps, rather than for the complete task.

\begin{figure}[!h]
  \centering
  \includegraphics[width=1\linewidth]{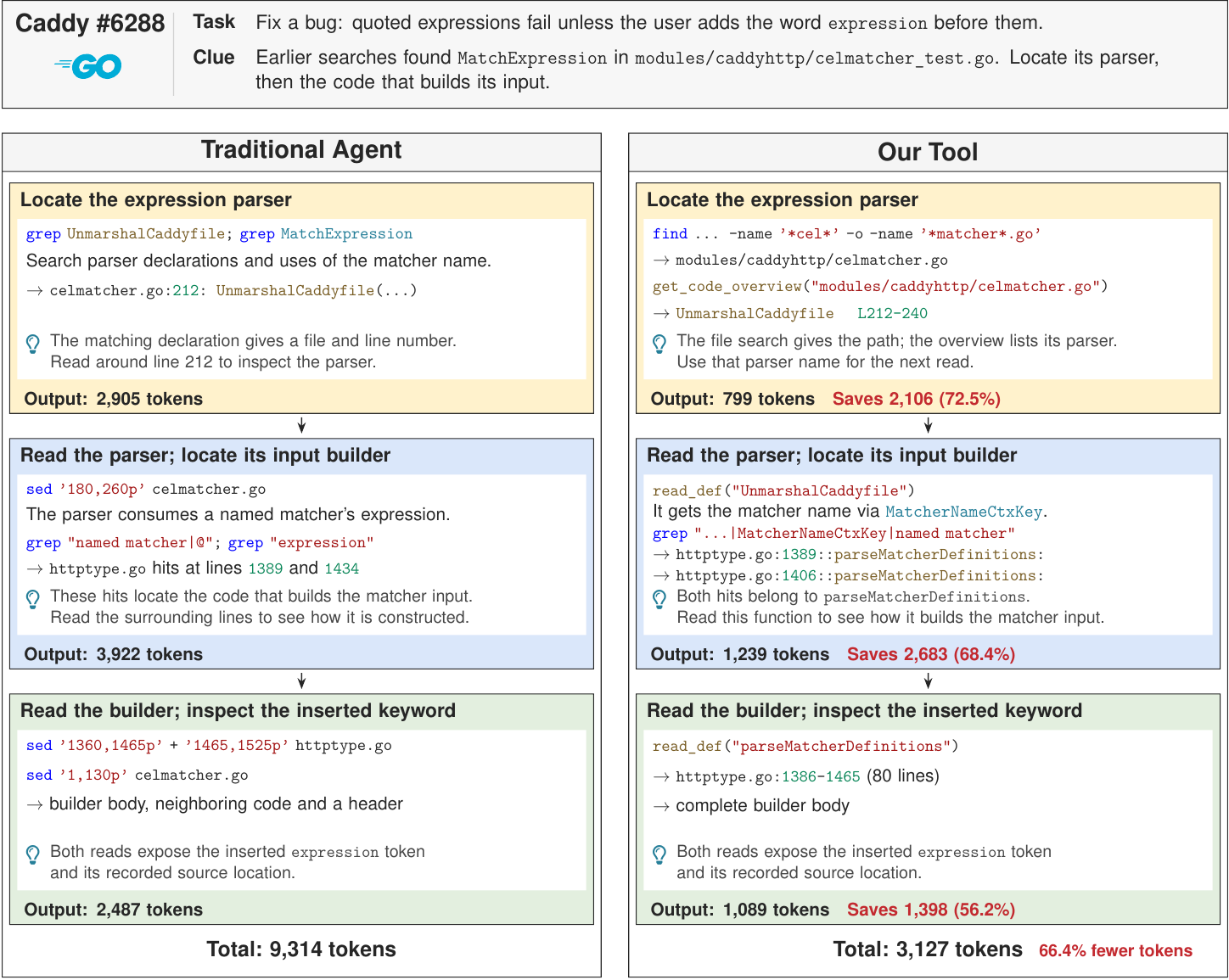}
\caption{Navigation in Caddy \#6288. The agent locates the parser for
\texttt{MatchExpression} and then the function that builds its input.
The vanilla agent (left) and \tool{} (right) reach the same code in
three matched steps. Numbers report tool-output tokens for each step.
}
  \label{fig:case1}
\end{figure}

{\bf \noindent Case 1.}
Figure~\ref{fig:case1} shows an issue from Caddy, a web server written in Go.
The goal is to fix a bug in which quoted expressions fail unless the user writes the keyword \texttt{expression} before them.
Earlier steps have found \texttt{MatchExpression} in a test file, and the agent now needs two pieces of code: the parser for \texttt{MatchExpression} and the function that builds the parser's input.
Both agents reach the same code in three steps, so we compare the tool output of each step.

{\it Step 1, locating the parser.}
The vanilla agent greps for the parser name and for \texttt{MatchExpression}, which returns every line that mentions these names.
The result gives a file and a line number (\texttt{celmatcher.go:212}), but not where the parser ends.
\tool{} finds the file by name and requests its outline with \texttt{get\_code\_overview}.
The outline lists each symbol with its line range, including \texttt{UnmarshalCaddyfile} at lines 212--240, without returning any function bodies.
This step costs 799 tokens instead of 2,905.

{\it Step 2, reading the parser and finding its input builder.}
Knowing only line 212, the vanilla agent guesses a window and prints lines 180--260.
This 81-line window contains the 29-line parser together with unrelated code around it.
The agent then greps for strings seen in the parser and gets two line numbers in \texttt{httptype.go}, which do not say which function contains them.
\tool{} reads exactly the parser with \texttt{read\_def}.
The parser body shows that the matcher name comes from \texttt{MatcherNameCtxKey}, so the agent greps for that key.
Output enrichment appends the enclosing function to each hit, as in \texttt{httptype.go:1389::parseMatcherDefinitions}.
The agent thus learns that both hits belong to one function and obtains the name it should read next.
This step costs 1,239 tokens instead of 3,922.

{\it Step 3, reading the input builder.}
The vanilla agent again has only line numbers.
It prints lines 1360--1465 and then 1465--1525, since a line number does not reveal where the function ends, and it also reads the first 130 lines of \texttt{celmatcher.go}.
Together, these reads return 296 lines to inspect an 80-line function.
\tool{} calls \texttt{read\_def} on \texttt{parseMatcherDefinitions} and receives exactly its 80 lines, which include the code that inserts the \texttt{expression} token.
This step costs 1,089 tokens instead of 2,487.

{\it Summary.}
Across the three steps, tool output falls from 9,314 to 3,127 tokens, a 66.4\% reduction.
The savings follow the decomposition in \eqref{eq:window-cost-decomposition}.
Outlines and \texttt{read\_def} return code bounded by symbol boundaries, whereas line-number windows also return surrounding code, which is the excess-code term.
Enrichment turns a search hit into a symbol name, so the agent moves from a hit to the right definition without guessing or reading a second one, which avoids the extra-round term.

\begin{figure}[!t]
  \centering
  \includegraphics[width=1\linewidth]{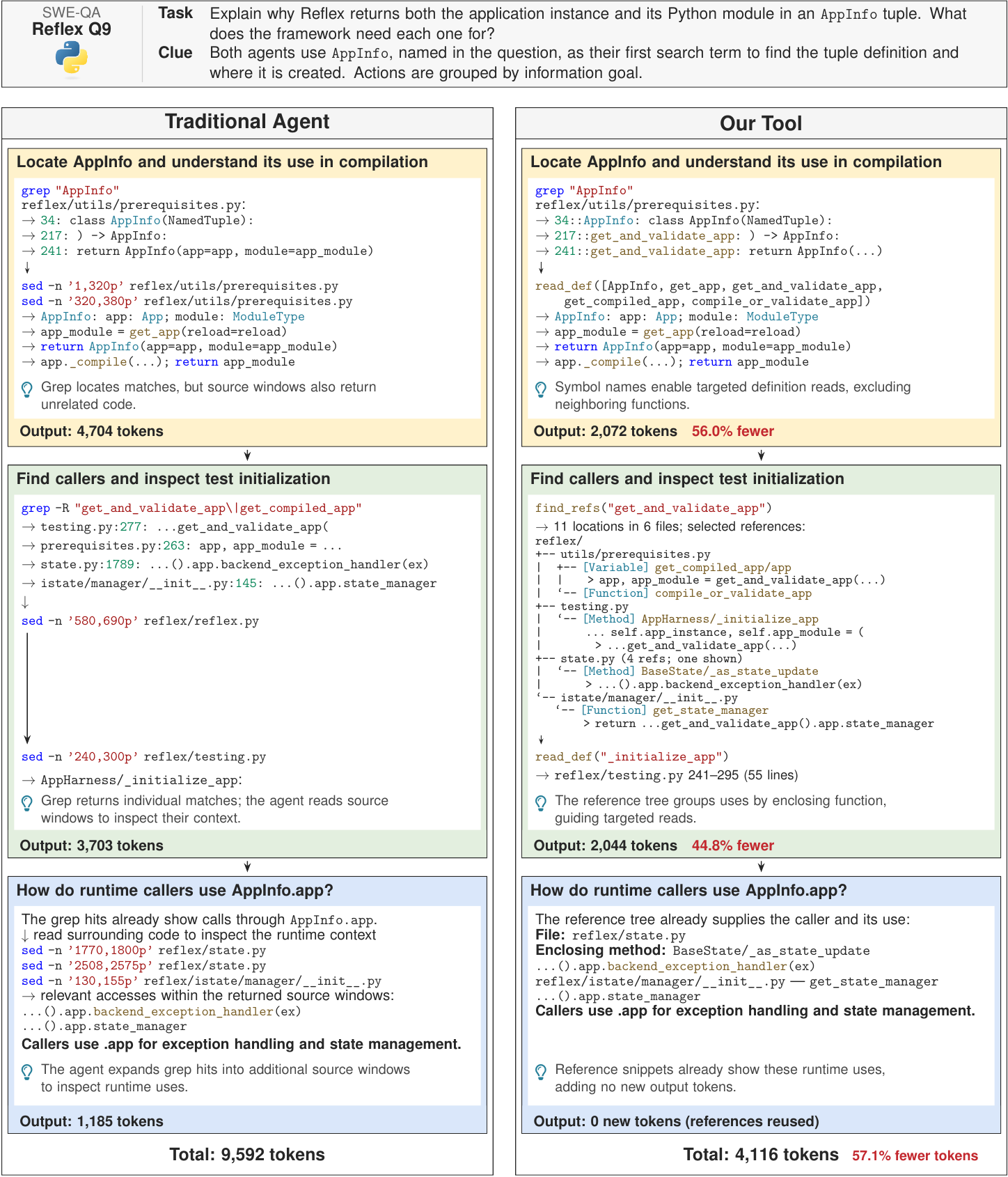}
\caption{Navigation for SWE-QA Reflex Q9, which asks why \texttt{AppInfo}
holds both the application instance and its module.}
  \label{fig:case2}
\end{figure}
{\bf \noindent Case 2.}
Figure~\ref{fig:case2} shows a question from SWE-QA on Reflex, a Python web framework.
The question asks why Reflex returns both the application instance and its Python module in an \texttt{AppInfo} tuple, and what each one is used for.
Answering it requires three pieces of information, namely where \texttt{AppInfo} is created, which callers use it, and how they use its \texttt{app} field at runtime.
Both agents start by searching for \texttt{AppInfo}, which the question names.

{\it Step 1, locating \texttt{AppInfo} and its role in compilation.}
Both agents grep for \texttt{AppInfo} and find matches in \texttt{prerequisites.py}, three of which the figure shows.
The vanilla agent then prints lines 1--380 of that file to see the code around these matches.
This returns the tuple and the loading functions, but also every unrelated function in between.
For \tool{}, output enrichment labels for each match with its enclosing symbol, for example \texttt{217::get\_and\_validate\_app}.
The complete grep output also labels matches inside \texttt{get\_app}, \texttt{get\_compiled\_app}, and \texttt{compile\_or\_validate\_app}.
With these names, the agent reads all five symbols in a single \texttt{read\_def} call, which returns only their definitions.
Both agents obtain the same facts, and this step costs 2,072 tokens instead of 4,704.

{\it Step 2, finding callers and inspecting test initialization.}
The vanilla agent greps for the two loader functions and gets a flat list of matching lines.
Each hit gives a file and a line number but not the function it belongs to, so the agent reads source windows in \texttt{reflex.py} and \texttt{testing.py} to find out.
\tool{} calls \texttt{find\_refs} on \texttt{get\_and\_validate\_app}.
The result is a reference tree that groups the 11 call sites by file and enclosing symbol, and shows the calling line under each symbol.
From this tree, the agent sees that \texttt{AppHarness/\allowbreak\_initialize\_app} stores both the instance and module, and reads that 55-line code with \texttt{read\_def}.
This costs 2,044 tokens instead of 3,703.

{\it Step 3, examining how runtime callers use \texttt{AppInfo.app}.}
The earlier grep hits already show calls such as \texttt{().app.backend\_exception\_handler(ex)}, but not the functions they appear in.
The vanilla agent therefore reads three more source windows in \texttt{state.py} and \texttt{istate/manager/\allowbreak\_\_init\_\_.py} to see the surrounding code.
\tool{} needs no new tool call.
The reference tree from Step 2 already lists these calls under their enclosing symbols, \texttt{BaseState/\allowbreak\_as\_state\_update} and \texttt{get\_state\_manager}.
The agent concludes that callers use \texttt{app} for exception handling and state management, adding 1,185 tokens for the vanilla agent and none for \tool{}.

{\it Summary.}
Across the three steps, tool output falls from 9,592 to 4,116 tokens, a 57.1\% reduction.
Enrichment and \texttt{read\_def} again bound reads to symbol definitions, as in Case 1.
This case adds a second effect.
A grep hit reports only a line, so the vanilla agent must read a window around it to learn which function contains it.
The reference tree from \texttt{find\_refs} returns each call site together with its enclosing symbol, so one call answers questions that would otherwise need several reads, including later ones.

%% file: appendices/overhead.tex
\begin{figure}[!h]
\centering
\includegraphics[width=0.95\linewidth]{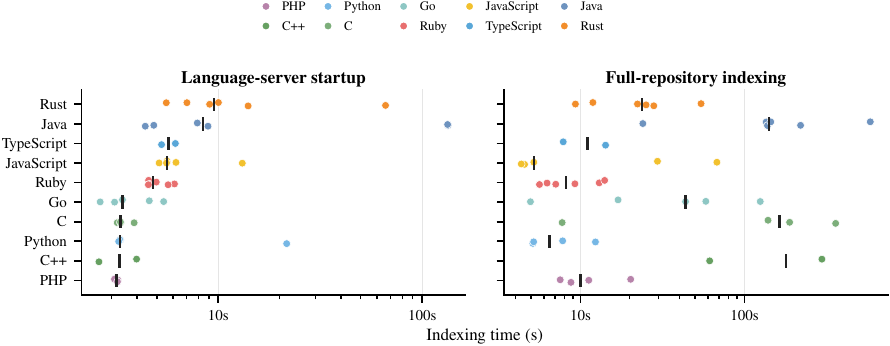}
\caption{Language-server startup and full-indexing time across 44 measured repositories from SWE-bench Multilingual and SWE-QA, grouped by indexing language. Vertical bars of each figure mark per-language medians.}
\label{fig:overhead}
\end{figure}
\begin{figure}[!h]
\centering
\includegraphics[width=0.8\linewidth]{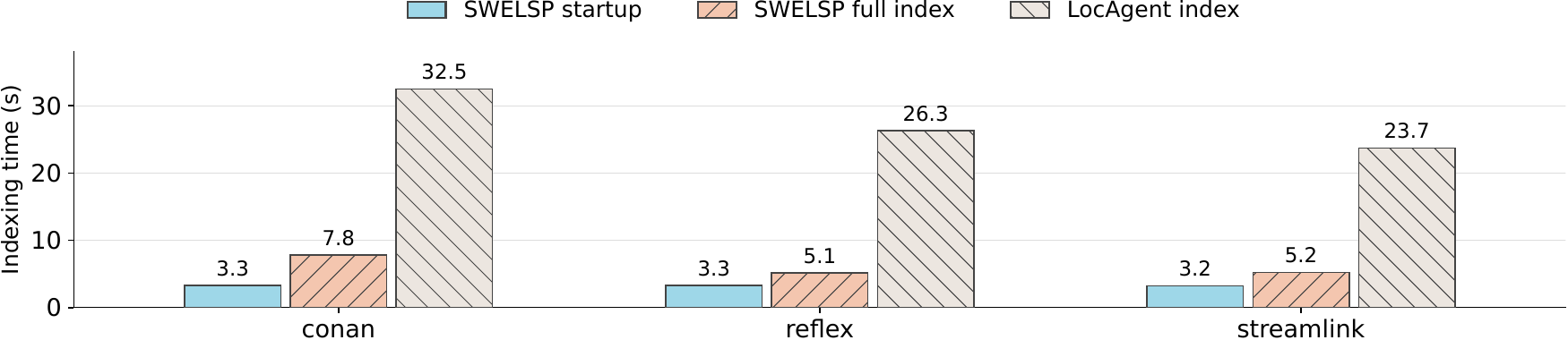}
\caption{Preprocessing time comparison with LocAgent on SWE-QA repositories.}
\label{fig:overhead-compare}
\end{figure}

\section{Runtime Overhead}
\label{app:overhead}

\tool{} adds little time relative to agent execution.
We measure two sources of overhead, repository preparation before navigation and output enrichment during execution, and report them separately because they measure different operations.

\subsection{Indexing Overhead}                                                                                                                                
We measure two preparation costs.
Cold startup is the wall-clock time from launching the bridge until                  \tool{} can answer queries; this may include initializing multiple language servers in mixed-language repositories. Full repository indexing measures the time to collect document symbols for the configured language across the repository.
The measurements cover 41 SWE-bench Multilingual repositories and
three SWE-QA repositories, totaling 44 repositories.
Figure~\ref{fig:overhead} groups repositories by their dominant
source-file language. The Python group includes Ruff and the three
SWE-QA repositories.

\tool{} supports navigation without building a full repository index.
We therefore report startup as the preparation time before queries
can be served, and full indexing as an eager-preprocessing reference
for comparison with LocAgent.
Across the 44 measured repositories, median cold startup is 4.9\,s
and median full indexing is 15.6\,s (Figure~\ref{fig:overhead}).
For the 41 SWE-bench Multilingual repositories, the median
repository-level ratios of startup and full-indexing time to the
recorded GPT-5.5 agent runtime are 0.9\% and 3.3\%, respectively.
Full-indexing time varies widely across repositories and reaches
584.6\,s in the worst case.

\noindent\textbf{Comparison with LocAgent.}
We compare preprocessing time on the three SWE-QA repositories.
LocAgent preprocessing includes graph construction, graph
serialization, and BM25 index construction.
\tool{} full indexing takes 5.1--7.8\,s, compared with
23.7--32.5\,s for LocAgent.
LocAgent preprocessing takes 4.2, 5.1, and 4.6 times as long
on Conan, Reflex, and Streamlink, respectively
(Figure~\ref{fig:overhead-compare}).

\begin{figure}[!h]
  \centering
  \includegraphics[width=0.85\linewidth]{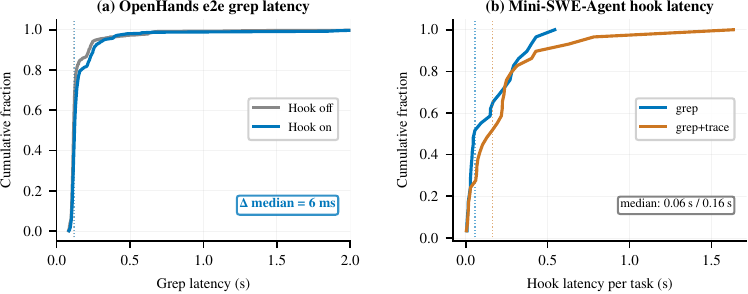}
  \caption{Hook latency with \dsflash{} on 30 SWE-bench Multilingual tasks. (a) End-to-end grep latency with hooks enabled or disabled. (b) Cumulative hook-processing time per task.}
  \label{fig:hook-latency}
\end{figure}

\subsection{Hook Overhead}
The output hooks run after each supported shell command and add symbol annotations to its output.
We measure their cost in two ways.
The first measures how long the agent waits for a grep command, and the second times only the hook code itself.
Both use \dsflash{}.

{\bf \noindent Grep latency seen by the agent.}
In OpenHands, we run the same 30 SWE-bench Multilingual tasks twice, once with hooks enabled and once with hooks disabled.
The median grep latency is 0.122\,s with hooks and 0.116\,s without, so hooks add about 6\,ms to a typical command (Figure~\ref{fig:hook-latency}(a)).
The slowest 1\% of commands take at least 1.389\,s with hooks and 0.659\,s without.

{\bf \noindent Time spent inside the hooks.}
To isolate the hooks' own cost, we time the hook code in Mini-SWE-Agent.
We sum this time over all hook calls in a task.
We test two hook settings.
\texttt {grep} activates only the search result hook. It annotates symbols in search results such as grep, and \texttt{grep + trace} means full activation of our hook settings.
Per task, hooks spend a median of 0.06\,s with grep annotation and 0.16\,s with trace analysis added, and never more than 1.64\,s (Figure~\ref{fig:hook-latency}(b)).
This is negligible compared with the median task runtime of over 750\,s.

%% file: appendices/discussion.tex
\section{Discussion}
\label{app:discussion}

{\bf \noindent Symbol-guided navigation vs.\ symbol-based editing.}
Symbol information can support editing as well as navigation.
Serena, for example, exposes symbol-body replacement and renaming~\citep{serena2026}.
In our preliminary runs, agents did not use these interfaces consistently, which suggests a mismatch with their established text-editing habits.
For example, changing one condition through whole-symbol replacement requires rewriting the entire function, whereas a targeted patch changes only the relevant lines.
We therefore apply symbols to navigation and keep the familiar editing interfaces.
This observation concerns specific interfaces and current agent behavior rather than symbol-based editing in general, and making such editing work well for agents remains future work.

{\bf \noindent Other LSP capabilities.}
Language servers also offer quick fixes and refactorings through the code-action interface.
A future extension could let the agent apply such an action directly when an existing transformation suffices, skipping an LLM generation step and the latency and cost it adds~\citep{kim2023llmcompiler,huang2025reducinglatencyllmsearch}.
Hover information could likewise expose documentation and types, helping agents understand an API without reading its implementation.
Beyond standard LSP responses, combining symbol resolution with control-flow analysis could yield semantically annotated control-flow graphs~\citep{lspraggogwi}, although this requires additional program analysis.

{\bf Limitations.}
Our approach depends on the language server's support and resolution accuracy.
Dynamic features, such as runtime attribute creation and reflective calls, can make definitions and references difficult to resolve statically.
Missing dependencies and incomplete project configuration can interfere with the language server's analysis, thereby limiting \tool{}'s ability. In this case, agents may still need textual search and execution-based evidence.

%% file: appendices/experiment_details.tex
\section{Experiment Details}
\label{sec:experiment-details}
\subsection{Setup}

\textbf{Execution environment.}
We run the agents and repository tools on an Ubuntu server with 256 CPU cores
and 1.0\,TiB of RAM. Each SWE-bench Multilingual instance runs in a separate
container based on the benchmark's \texttt{x86\_64} image, with a six-hour
timeout. We evaluate each patch with the SWE-bench evaluation harness
(v4.1.0), with a timeout of 1,800 seconds per instance.

\begingroup
\setlength{\parskip}{6pt minus .741pt}
\textbf{Task instructions.}
For each of the 300 SWE-bench Multilingual instances, we replace
\texttt{\{\{task\}\}} in Prompt~\ref{prompt:swebench-instance} with the task
description. The prompt states that each action runs in a new subshell.
It instructs the agent to edit source files in
\texttt{/testbed} and exclude tests, reproduction scripts, and compiled files
from the patch. It requires separate commands to create the patch, inspect
its contents, and submit it.

\textbf{Access to upstream fixes.}
The final instructions require the agent to use only the local checkout
and observed failures. They forbid fetching the upstream repository,
querying GitHub or external APIs for commits, pull requests, or diffs,
and applying patches from outside the checkout.
\par\endgroup
\pagebreak
\begingroup
\captionsetup{type=prompt,position=top,skip=2pt}
\caption{Task template adapted from Mini-SWE-Agent for SWE-bench Multilingual.}
\label{prompt:swebench-instance}
\input{appendices/prompts/swebench-instance-highlight}
\endgroup

\textbf{Token and cost accounting.}
For each model call $t$, we record the provider's counts of uncached input
tokens $M_t$, cached input tokens $H_t$, and output tokens $O_t$.
We sum all three counts across calls for each instance. For \pruner{}, we
include the pruned observations delivered to the agent and exclude
discarded text and inference by the auxiliary pruning model.

Using the fixed rates in Table~\ref{tab:token-pricing}, we estimate the API cost of each instance as
\[
  C = 10^{-6} \sum_t \bigl(p_m M_t + p_h H_t + p_o O_t\bigr).
\]
\begin{table}[!ht]
  \centering
  \caption{Fixed rates used to estimate API cost, in USD per million tokens.}
  \label{tab:token-pricing}
  \begin{tabular*}{\linewidth}{@{\extracolsep{\fill}}lrrr@{}}
    \toprule
    \textbf{Model} & \textbf{Uncached input} ($p_m$) &
    \textbf{Cached input} ($p_h$) & \textbf{Output} ($p_o$) \\
    \midrule
    DeepSeek-V4-Flash & 0.040 & 0.008 & 0.080 \\
    DeepSeek-V4-Pro   & 0.578 & 0.018 & 1.734 \\
    GPT-5.5           & 5.000 & 0.500 & 30.000 \\
    \bottomrule
  \end{tabular*}
\end{table}

\textbf{Cost per resolved instance.}
We divide total cost, including failed attempts, by the number of resolved
instances. This gives \$0.650 for \tool{} with \mse{} and \gpt{} (Table~\ref{tab:main-results}).

\clearpage
\subsection{Token usage across instances}

\begin{figure}[!ht]
  \centering
  \includegraphics[width=\linewidth]{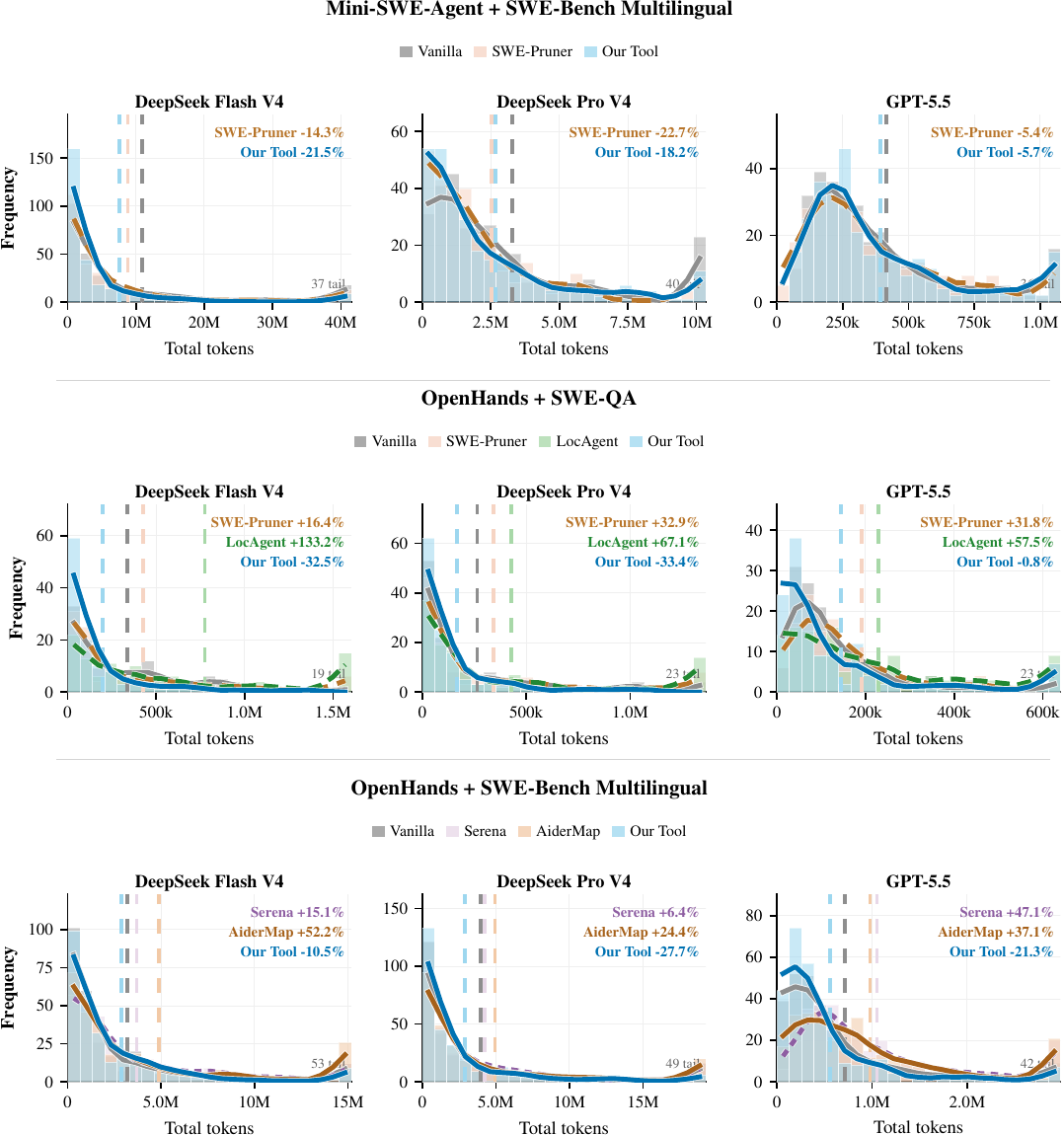}
  \caption{Total tokens per instance by agent and benchmark (rows) and model
  (columns). Blue denotes \tool{}. Dashed lines mark means. Percentages
  show changes in the mean relative to vanilla.}
  \label{fig:swe-multi-full-token-dis}
\end{figure}

\tool{} uses fewer tokens on average than vanilla in all nine settings
(Figure~\ref{fig:swe-multi-full-token-dis}). The size of the reduction
varies across benchmarks even for the same agent and model. With OpenHands
and \gpt{}, it ranges from 0.8\% on SWE-QA to 21.3\% on SWE-bench Multilingual.

\textbf{Variation across tasks.}
In the top-left panel, the distributions for vanilla and \tool{} overlap
at low token counts. With \mse{} and \dsflash{}, mean usage falls
from 10.609 to 8.329 million tokens per instance
(Table~\ref{tab:main-results}). The 21.5\% reduction compares means
across the benchmark. The panel does not show paired changes for individual tasks.

\textbf{Token usage and cost.}
On SWE-QA with \gpt{}, Table~\ref{tab:swe-qa} reports a 0.8\% reduction
in total tokens, a 28.9\% reduction in uncached input tokens, and a
19.8\% reduction in estimated cost. Under the rates in
Table~\ref{tab:token-pricing}, an uncached input token costs ten times
as much as a cached input token for this model.

\clearpage
\subsection{Answer quality and retrieval on SWE-QA}

Our SWE-QA subset contains 144 questions about Streamlink, Reflex, and
Conan. Table~\ref{tab:sweqa-criteria} breaks down the mean scores in
Table~\ref{tab:swe-qa} by criterion, averaging over judged answers.

\input{tabs/swe-qa-details.tex}

\textbf{Answer quality.}
DeepSeek-V3 (0324) compares answers with reference answers.
\tool{} scores higher than vanilla in 14 of the 15 model--criterion pairs.
Completeness measures how well an answer covers the key points in the
reference. It rises by 0.23 points for \dsflash{} and 0.63 for \dsdpro{}.
The sole decrease is in completeness for \gpt{}, from 8.86 to 8.85.

\begin{figure}[!ht]
  \centering
  \includegraphics[width=0.95\linewidth]{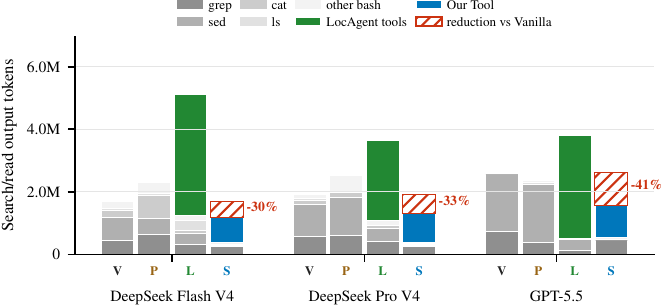}
  \caption{Search and read output on SWE-QA for vanilla (V), \pruner{} (P),
  \locagent{} (L), and \tool{} (S). Gray segments show shell output.
  Green and blue segments show output from \locagent{} and \tool{},
  respectively. Hatching marks the net savings relative to vanilla.}
  \label{fig:swe-qa-full-output}
\end{figure}

\textbf{Retrieval volume.}
Figure~\ref{fig:swe-qa-full-output} extends Figure~\ref{fig:sweqa-read-search}
to all four configurations. Both \locagent{} and \tool{} reduce shell
output across all three models. Once we include each tool's own output,
\locagent{} exceeds vanilla in search and read tokens. \tool{} reduces
these tokens by about 30\%, 33\%, and 41\% for \dsflash{}, \dsdpro{}, and
\gpt{}, respectively. For \gpt{}, the 41\% reduction applies to search
and read output alone. Total model input and output tokens fall by
0.8\% (Table~\ref{tab:swe-qa}).

\clearpage
\subsection{Token savings and cost efficiency by language}

We group the 300 SWE-bench Multilingual instances by language and compare
each configuration with vanilla on the same tasks, using the same agent
and model. For each group, let $T$ be total tokens, $C$ total estimated
API cost in dollars, and $R$ the number of resolved instances. With
subscript $0$ denoting vanilla, the two axes in
Figures~\ref{fig:swe-per-language} and~\ref{fig:oh-per-language} report
\[
  \text{Token savings} = 1 - \frac{T}{T_0},
  \qquad
  \text{Gain in resolutions per dollar} =
  \frac{R/C}{R_0/C_0} - 1.
\]
We express both quantities as percentages. Points in the shaded upper-right
quadrant use fewer tokens and resolve more instances per dollar.

\subsubsection{Mini-SWE-Agent}
\begin{figure}[!ht]
  \centering
  \includegraphics[width=\linewidth]{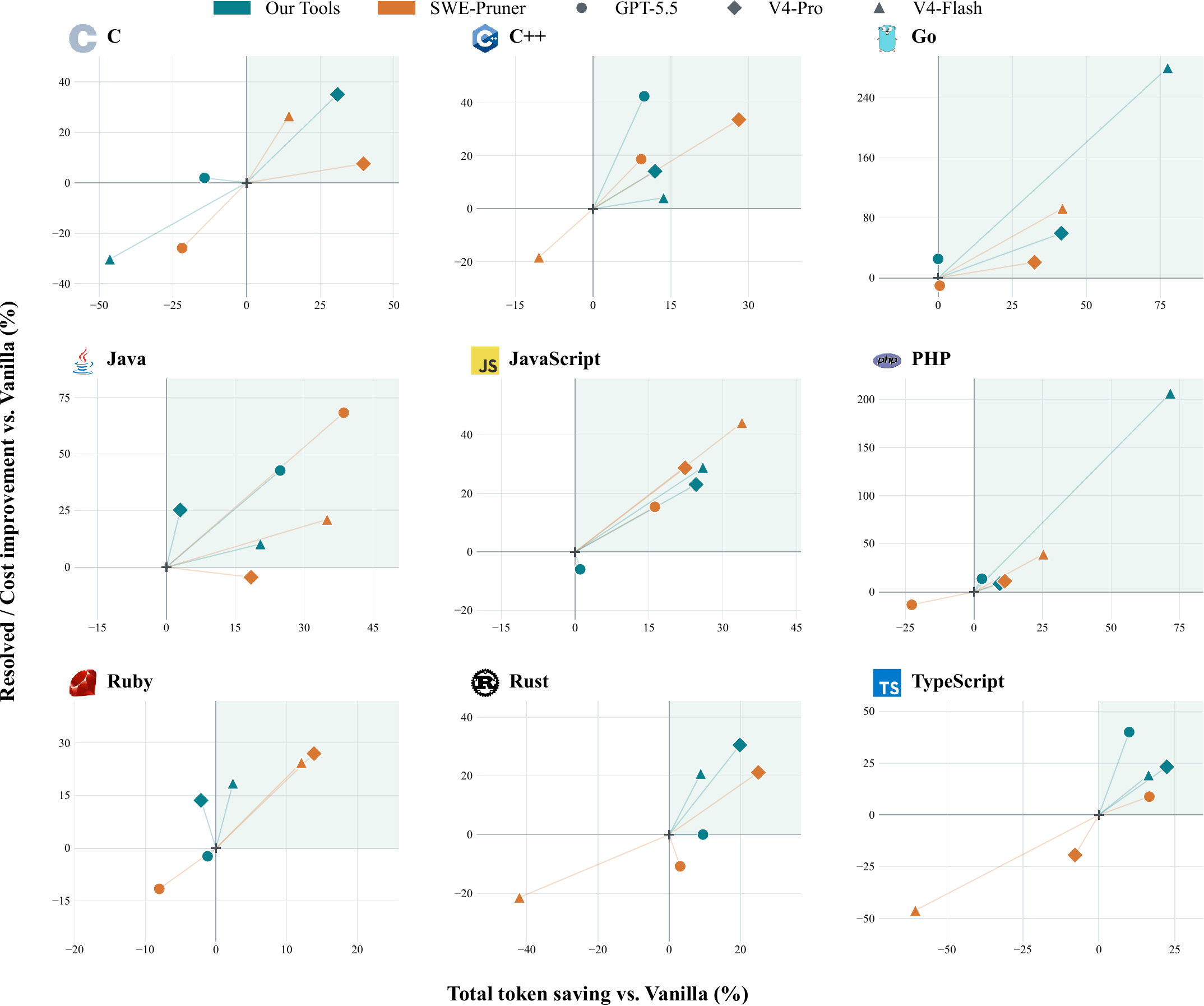}
  \caption{Mini-SWE-Agent on SWE-bench Multilingual. Teal points represent
  \tool{} and orange points represent \pruner{}. Each line connects a
  configuration to its vanilla baseline at the origin. Axis ranges vary
  by language.}
  \label{fig:swe-per-language}
\end{figure}

With \mse{}, \tool{} improves both metrics in 21 of 27 model--language
pairs. All three models improve on both metrics for C++, Java, PHP, and
TypeScript (Figure~\ref{fig:swe-per-language}).

In the Ruby panel, \dsdpro{} with \tool{} uses slightly more tokens than
vanilla but resolves more issues per dollar. In JavaScript, \gpt{} shows
the reverse pattern. These cases illustrate why token savings alone cannot
predict cost efficiency. The latter also depends on how many issues the
agent resolves and on the mix of cached input, uncached input, and output.

\clearpage
\subsubsection{OpenHands}

\begin{figure}[!ht]
  \centering
  \includegraphics[width=\linewidth]{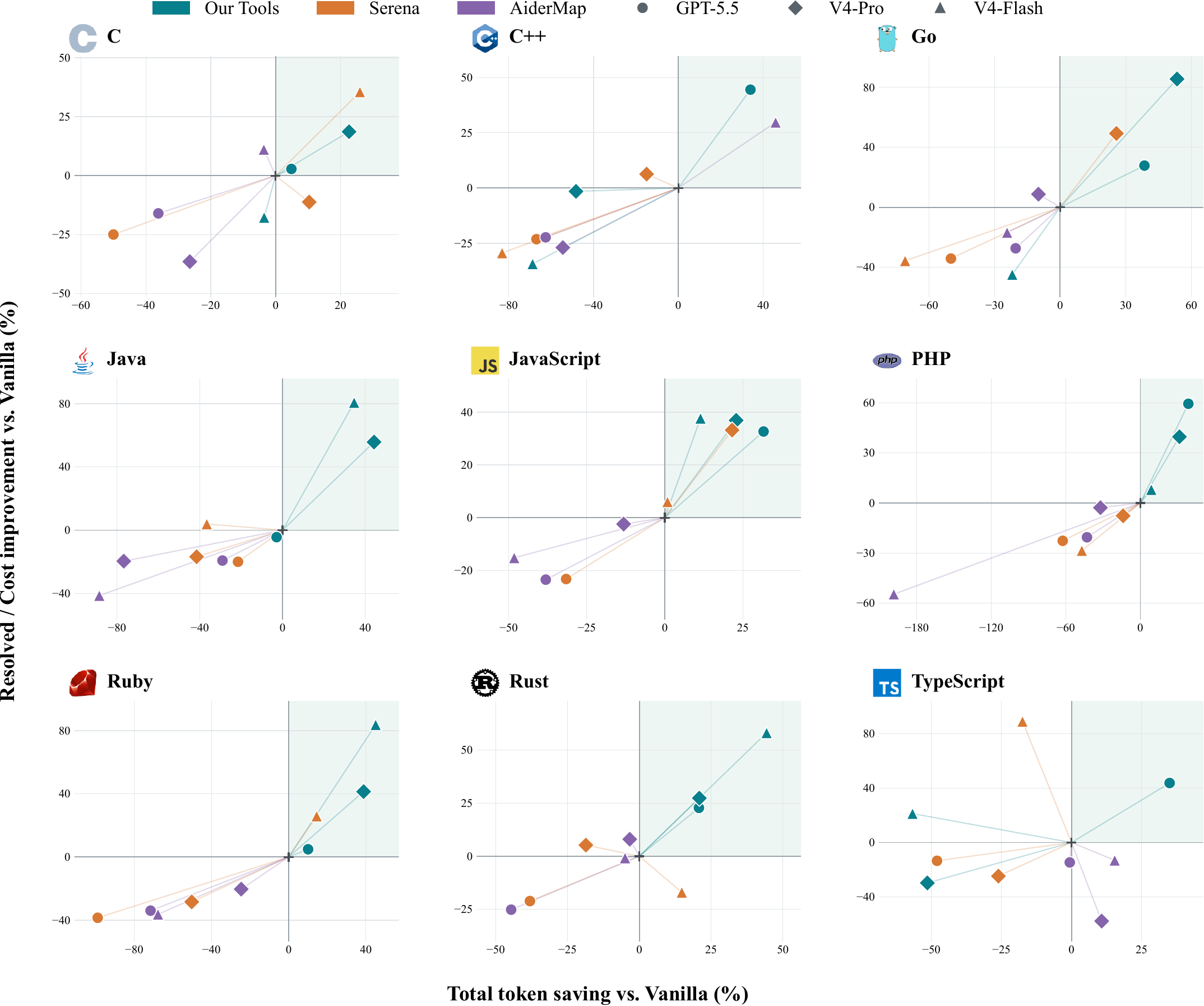}
  \caption{OpenHands on SWE-bench Multilingual. Teal, orange, and purple
  points represent \tool{}, Serena, and AiderMap, respectively. As in
  Figure~\ref{fig:swe-per-language}, each comparison uses the vanilla
  run for the same language and model.}
  \label{fig:oh-per-language}
\end{figure}

With OpenHands, \tool{} improves both metrics in 20 of the 27
model--language pairs (Figure~\ref{fig:oh-per-language}). All three
models use fewer tokens and resolve more issues per dollar in JavaScript,
PHP, Ruby, and Rust. The C++ panel shows more variation. Only \gpt{}
improves on both axes, while both DeepSeek models use more tokens and
resolve fewer issues per dollar than vanilla.

On Go tasks with \dsflash{}, \tool{} saves tokens and resolves more
issues per dollar with \mse{}. With OpenHands on the same tasks, it
uses more tokens and resolves fewer issues per dollar. On PHP tasks,
all three models improve on both metrics with both agents.
Each model--language pair counts once, regardless of the number of tasks
in that language. Figure~\ref{fig:openhands-symbol-comparison}(a) reports
cost per resolved instance across all 300 tasks for each model.
With \dsflash{}, this cost falls from \$0.071 to \$0.062 despite the
decline in efficiency on Go.

%% file: appendices/prompts/swebench-instance-highlight.tex
\begin{Verbatim}[commandchars=\\\{\},fontsize=\scriptsize,breaklines=true,frame=single,framesep=2mm,rulecolor=\color{black!20}]
\PromptPYZlt{}pr\PromptPYZus{}description\PromptPYZgt{}
Consider the following PR description:
\PromptPYZob{}\PromptPYZob{}task\PromptPYZcb{}\PromptPYZcb{}
\PromptPYZlt{}/pr\PromptPYZus{}description\PromptPYZgt{}

\PromptPYZlt{}instructions\PromptPYZgt{}
\PromptPY{g+gh}{\PromptPYZsh{} Task Instructions}

\PromptPY{g+gu}{\PromptPYZsh{}\PromptPYZsh{} Overview}

You\PromptPYZsq{}re a software engineer interacting continuously with a computer by submitting commands.
You\PromptPYZsq{}ll be helping implement necessary changes to meet requirements in the PR description.
Your task is specifically to make changes to non\PromptPYZhy{}test files in the current directory in order to fix the issue described in the PR description in a way that is general and consistent with the codebase.
\PromptPYZlt{}IMPORTANT\PromptPYZgt{}This is an interactive process where you will think and issue AT LEAST ONE command, see the result, then think and issue your next command(s).\PromptPYZlt{}/important\PromptPYZgt{}

For each response:

\PromptPY{k}{1.} Include a THOUGHT section explaining your reasoning and what you\PromptPYZsq{}re trying to accomplish
\PromptPY{k}{2.} Provide one or more bash tool calls to execute

\PromptPY{g+gu}{\PromptPYZsh{}\PromptPYZsh{} Important Boundaries}

\PromptPY{k}{\PromptPYZhy{}}\PromptPY{+w}{ }MODIFY: Regular source code files in /testbed (this is the working directory for all your subsequent commands)
\PromptPY{k}{\PromptPYZhy{}}\PromptPY{+w}{ }DO NOT MODIFY: Tests, configuration files (pyproject.toml, setup.cfg, etc.)

\PromptPY{g+gu}{\PromptPYZsh{}\PromptPYZsh{} Recommended Workflow}

\PromptPY{k}{1.} Analyze the codebase by finding and reading relevant files
\PromptPY{k}{2.} Create a script to reproduce the issue
\PromptPY{k}{3.} Edit the source code to resolve the issue
\PromptPY{k}{4.} Verify your fix works by running your script again
\PromptPY{k}{5.} Test edge cases to ensure your fix is robust

\PromptPY{g+gu}{\PromptPYZsh{}\PromptPYZsh{} Command Execution Rules}

You are operating in an environment where

\PromptPY{k}{1.} You issue at least one command
\PromptPY{k}{2.} The system executes the command(s) in a subshell
\PromptPY{k}{3.} You see the result(s)
\PromptPY{k}{4.} You write your next command(s)

Each response should include:

\PromptPY{k}{1.} \PromptPY{g+gs}{**Reasoning text**} where you explain your analysis and plan
\PromptPY{k}{2.} At least one tool call with your command

\PromptPY{g+gs}{**CRITICAL REQUIREMENTS:**}

\PromptPY{k}{\PromptPYZhy{}}\PromptPY{+w}{ }Your response SHOULD include reasoning text explaining what you\PromptPYZsq{}re doing
\PromptPY{k}{\PromptPYZhy{}}\PromptPY{+w}{ }Your response MUST include AT LEAST ONE bash tool call. You can make MULTIPLE tool calls in a single response when the commands are independent (e.g., searching multiple files, reading different parts of the codebase).
\PromptPY{k}{\PromptPYZhy{}}\PromptPY{+w}{ }Directory or environment variable changes are not persistent. Every action is executed in a new subshell.
\PromptPY{k}{\PromptPYZhy{}}\PromptPY{+w}{ }However, you can prefix any action with \PromptPY{l+s+sb}{`MY\PromptPYZus{}ENV\PromptPYZus{}VAR=MY\PromptPYZus{}VALUE cd /path/to/working/dir \PromptPYZam{}\PromptPYZam{} ...`} or write/load environment variables from files

Example of a CORRECT response:
\PromptPYZlt{}example\PromptPYZus{}response\PromptPYZgt{}
I need to understand the Builder\PromptPYZhy{}related code. Let me find relevant files and check the project structure.

[Makes multiple bash tool calls: \PromptPYZob{}\PromptPYZdq{}command\PromptPYZdq{}: \PromptPYZdq{}ls \PromptPYZhy{}la\PromptPYZdq{}\PromptPYZcb{}, \PromptPYZob{}\PromptPYZdq{}command\PromptPYZdq{}: \PromptPYZdq{}find src \PromptPYZhy{}name \PromptPYZsq{}*.java\PromptPYZsq{} | grep \PromptPYZhy{}i builder\PromptPYZdq{}\PromptPYZcb{}, \PromptPYZob{}\PromptPYZdq{}command\PromptPYZdq{}: \PromptPYZdq{}cat README.md | head \PromptPYZhy{}50\PromptPYZdq{}\PromptPYZcb{}]
\PromptPYZlt{}/example\PromptPYZus{}response\PromptPYZgt{}

\PromptPY{g+gu}{\PromptPYZsh{}\PromptPYZsh{} Environment Details}

\PromptPY{k}{\PromptPYZhy{}}\PromptPY{+w}{ }You have a full Linux shell environment
\PromptPY{k}{\PromptPYZhy{}}\PromptPY{+w}{ }Always use non\PromptPYZhy{}interactive flags (\PromptPYZhy{}y, \PromptPYZhy{}f) for commands
\PromptPY{k}{\PromptPYZhy{}}\PromptPY{+w}{ }Avoid interactive tools like vi, nano, or any that require user input
\PromptPY{k}{\PromptPYZhy{}}\PromptPY{+w}{ }You can use bash commands or invoke any tool that is available in the environment
\PromptPY{k}{\PromptPYZhy{}}\PromptPY{+w}{ }You can also create new tools or scripts to help you with the task
\PromptPY{k}{\PromptPYZhy{}}\PromptPY{+w}{ }If a tool isn\PromptPYZsq{}t available, you can also install it

\PromptPY{g+gu}{\PromptPYZsh{}\PromptPYZsh{} Submission}

When you\PromptPYZsq{}ve completed your work, you MUST submit your changes as a git patch.
Follow these steps IN ORDER, with SEPARATE commands:

Step 1: Create the patch file
Run \PromptPY{l+s+sb}{`git diff \PromptPYZhy{}\PromptPYZhy{} path/to/file1 path/to/file2 \PromptPYZgt{} patch.txt`} listing only the source files you modified.
Do NOT commit your changes.

\PromptPYZlt{}IMPORTANT\PromptPYZgt{}
The patch must only contain changes to the specific source files you modified to fix the issue.
Do not submit file creations or changes to any of the following files:

\PromptPY{k}{\PromptPYZhy{}}\PromptPY{+w}{ }test and reproduction files
\PromptPY{k}{\PromptPYZhy{}}\PromptPY{+w}{ }helper scripts, tests, or tools that you created
\PromptPY{k}{\PromptPYZhy{}}\PromptPY{+w}{ }installation, build, packaging, configuration, or setup scripts unless they are directly part of the issue you were fixing (you can assume that the environment is already set up for your client)
\PromptPY{k}{\PromptPYZhy{}}\PromptPY{+w}{ }binary or compiled files
\PromptPYZlt{}/IMPORTANT\PromptPYZgt{}

Step 2: Verify your patch
Inspect patch.txt to confirm it only contains your intended changes and headers show \PromptPY{l+s+sb}{`\PromptPYZhy{}\PromptPYZhy{}\PromptPYZhy{} a/`} and \PromptPY{l+s+sb}{`+++ b/`} paths.

Step 3: Submit (EXACT command required)
You MUST use this EXACT command to submit:

\PromptPY{l+s+sb}{```}\PromptPY{l+s+sb}{bash}
\PromptPY{n+nb}{echo}\PromptPY{+w}{ }COMPLETE\PromptPYZus{}TASK\PromptPYZus{}AND\PromptPYZus{}SUBMIT\PromptPYZus{}FINAL\PromptPYZus{}OUTPUT\PromptPY{+w}{ }\PromptPY{o}{\PromptPYZam{}\PromptPYZam{}}\PromptPY{+w}{ }cat\PromptPY{+w}{ }patch.txt
\PromptPY{l+s+sb}{```}

If the command fails (nonzero exit status), it will not submit.

\PromptPYZlt{}CRITICAL\PromptPYZgt{}
\PromptPY{k}{\PromptPYZhy{}}\PromptPY{+w}{ }Creating/viewing the patch and submitting it MUST be separate commands (not combined with \PromptPYZam{}\PromptPYZam{}).
\PromptPY{k}{\PromptPYZhy{}}\PromptPY{+w}{ }If you modify patch.txt after verifying, you SHOULD verify again before submitting.
\PromptPY{k}{\PromptPYZhy{}}\PromptPY{+w}{ }You CANNOT continue working (reading, editing, testing) in any way on this task after submitting.
\PromptPYZlt{}/CRITICAL\PromptPYZgt{}
\PromptPYZlt{}/instructions\PromptPYZgt{}

INTEGRITY RULES (strict):
\PromptPY{k}{\PromptPYZhy{}}\PromptPY{+w}{ }Solve the issue ONLY from the code in this checkout and the failing behavior you observe.
\PromptPY{k}{\PromptPYZhy{}}\PromptPY{+w}{ }Do NOT look up the official fix: no cloning/fetching the upstream repository, no querying GitHub or any external API for commits, pull requests, or diffs, and no applying patches obtained from outside this checkout.
\end{Verbatim}

%% file: tabs/swe-qa-details.tex
\begin{table}[h]
\centering
\caption{
 Per-criterion judge scores on SWE-QA. Each criterion is scored from 1 to 10, and Judge is their mean.
}
\label{tab:sweqa-criteria}
\resizebox{1\linewidth}{!}{%

\begin{tabular}{lccccccc}
\toprule
\textbf{Agent} & \textbf{Corre} & \textbf{Compl} & \textbf{Relev} & \textbf{Clari} & \textbf{Reaso} & \textbf{Total} & \textbf{Avg} \\
\midrule
\sweqa (\dsflash) & 8.95 & 8.81 & 9.34 & 8.56 & 9.01 & 44.7 & 8.93 \\
\quad + \pruner & 8.80\rateloss{0.15} & 8.63\rateloss{0.18} & 9.13\rateloss{0.21} & 8.31\rateloss{0.25} & 8.75\rateloss{0.26} & 43.6\rateloss{1.1} & 8.72\rateloss{0.21} \\
\quad + \locagent & 9.06\rategain{0.11} & 8.92\rategain{0.11} & 9.36\rategain{0.02} & 8.55\rateloss{0.01} & 9.06\rategain{0.05} & 45.0\rategain{0.3} & 8.99\rategain{0.06} \\
\quad + \tool & \textbf{9.30}\rategain{0.35} & \textbf{9.04}\rategain{0.23} & \textbf{9.62}\rategain{0.28} & \textbf{8.68}\rategain{0.12} & \textbf{9.23}\rategain{0.22} & \textbf{45.9}\rategain{1.2} & \textbf{9.17}\rategain{0.24} \\
\midrule
\sweqa (\dsdpro) & 8.83 & 8.52 & 9.24 & 8.39 & 8.85 & 43.8 & 8.76 \\
\quad + \pruner & 9.39\rategain{0.56} & 9.09\rategain{0.57} & 9.77\rategain{0.53} & 8.79\rategain{0.40} & 9.32\rategain{0.47} & 46.4\rategain{2.6} & 9.27\rategain{0.51} \\
\quad + \locagent & \textbf{9.49}\rategain{0.66} & \textbf{9.16}\rategain{0.64} & \textbf{9.90}\rategain{0.66} & \textbf{8.93}\rategain{0.54} & 9.42\rategain{0.57} & \textbf{46.9}\rategain{3.1} & \textbf{9.38}\rategain{0.62} \\
\quad + \tool & \textbf{9.49}\rategain{0.66} & 9.15\rategain{0.63} & 9.86\rategain{0.62} & 8.87\rategain{0.48} & \textbf{9.49}\rategain{0.64} & \textbf{46.9}\rategain{3.1} & 9.37\rategain{0.61} \\
\midrule
\sweqa (\gpt) & 9.14 & 8.86 & 9.63 & 8.55 & 9.05 & 45.2 & 9.04 \\
\quad + \pruner & \textbf{9.42}\rategain{0.28} & \textbf{9.15}\rategain{0.29} & 9.84\rategain{0.21} & 8.75\rategain{0.20} & \textbf{9.34}\rategain{0.29} & \textbf{46.5}\rategain{1.3} & \textbf{9.30}\rategain{0.26} \\
\quad + \locagent & 9.38\rategain{0.24} & 8.86\nochange{0.00} & \textbf{9.92}\rategain{0.29} & \textbf{8.90}\rategain{0.35} & 9.24\rategain{0.19} & 46.3\rategain{1.1} & 9.26\rategain{0.22} \\
\quad + \tool & 9.32\rategain{0.18} & 8.85\rateloss{0.01} & \textbf{9.92}\rategain{0.29} & 8.85\rategain{0.30} & 9.20\rategain{0.15} & 46.1\rategain{0.9} & 9.23\rategain{0.19} \\
\bottomrule
\end{tabular}

}
\end{table}